%% file: main.tex
\documentclass[letterpaper]{article} 
\usepackage{aaai2027}  
\usepackage[hyphens]{url}  
\usepackage{graphicx} 
\usepackage{natbib}  
\usepackage{caption} 
\usepackage{amsmath}
\usepackage{amssymb}
\usepackage{multirow}
\usepackage{array}
\usepackage{booktabs}
\usepackage{enumitem}
\usepackage{tabularx}
\usepackage[ruled,linesnumbered]{algorithm2e}
\usepackage{import}


\newcommand{\bench}{\textsc{RebuttalThreads}}
\newcommand{\dialogic}{\textsc{Dialogic}}

\title{When the Reviewer Goes Silent, Who Answers the Rebuttal?}
\author{
    Jiabin Fan$^{1}$, Shanzhi Zhang$^{5}$, Xinjia Fan$^1$, Zijun Wu$^2$, Lili Mou$^{1,3}$, Dezhi Ye$^{4}$\corresponding  \\
}
\affiliations{
    $^1$Dept. Computing Science, Alberta Machine Intelligence Institute (Amii), University of Alberta \\
    $^2$RBC Borealis \quad  $^3$Canada CIFAR AI Chair \quad 
    $^4$Tencent \quad $^5$TCL Industrial Research Institute \\
    jiabin@ualberta.ca \quad zhangshanzhi1@gmail.com \quad xinjia2@ualberta.ca  \\
    zijun.wu@rbc.com \quad
    doublepower.mou@gmail.com \quad dezhiye@tencent.com  \\
}

\begin{document}
\maketitle

\begin{abstract}
Peer review for computer science conference papers often depends not only on the initial reviews but also on how reviewers re-engage after authors submit a rebuttal.
When a reviewer remains silent, it becomes unclear which concerns were resolved, which still stand, and whether the reviewer's assessment would have changed.
The missing response introduces noise into the peer-review process and potentially excludes valuable work from publication.
We take a computational approach to this gap, casting it as a prediction task we call \emph{silent-reviewer assistance}:
given a manuscript, an initial review, and an author rebuttal,
a system should produce (1) a synthesized reviewer follow-up and (2) a score-update prediction.
To support this task, we introduce \bench{}, a multi-venue benchmark of review--author discussion records with observed follow-ups and score updates.
We further propose \dialogic{}, an argumentation-theoretic algorithm grounded in Toulmin–Walton theory.
\dialogic{} reads a review as a set of concerns and asks, for each one, whether the rebuttal actually answers it or only appears to, recording every verdict in an auditable per-concern ledger that drives both outputs.
Together, \bench{} and \dialogic{} provide the first task formulation, evaluation resource, and auditable baseline for the silent-reviewer setting. Our code is released at \url{https://github.com/jiabinfan/RebuttalThreads.git}.
\end{abstract}

\input{sections/1_introduction}
\input{sections/2_related_work}
\input{sections/3_benchmark}
\input{sections/4_method}
\input{sections/5_evaluation}
\input{sections/7_conclusion}

\section{Acknowledgments}
We thank Dr. Saab Mansour for his insightful discussion. Zijun Wu's contribution to this work was done at the University of Alberta.

\bibliography{references}

\import{supplementary/}{supplementary}

\end{document}

%% file: sections/1_introduction.tex
\section{Introduction}

Peer review is the main mechanism by which research communities assess scholarly contributions and maintain publication quality \citep{shah2022challenges}. 
For many conferences in computer science, reviewers first evaluate a manuscript and record concerns in an initial review; authors then respond through a rebuttal, clarifying misunderstandings, answering questions, and providing additional evidence where possible\citep{gao2019rebuttal}. 
Ideally, this exchange helps reviewers update their assessment of the paper. 
However, many reviewers disengage after receiving the rebuttal, meaning that they neither acknowledge the authors' 
response nor revise their scores \citep{rogers2020what}. 
This silence is consequential because rebuttals often correct factual misunderstandings, clarify open questions, and sometimes
shift post-rebuttal evaluations \citep{gao2019rebuttal,liu2024anchoring}.
When a reviewer goes silent, the additional information supplied by the authors is left unacknowledged, 
and the review process may fall back to the reviewer's initial, potentially incomplete understanding. 
The silent-reviewer phenomenon therefore adds noise to peer review, 
increasing the risk that valuable work is underappreciated or that unresolved weaknesses receive too little scrutiny. 
This motivates decision-support tools that, given a silent reviewer's
evidence, reason about which concerns were resolved and how the reviewer would likely respond.

In this paper, we formulate \emph{silent-reviewer assistance}: 
given a submitted paper, an initial review, and an author rebuttal, a system should produce 
(1)~a \emph{synthesized reviewer follow-up}, a plausible post-rebuttal continuation of the review dialogue, 
and (2)~a \emph{score-update prediction}, a three-way classification of whether the reviewer would raise, keep, or lower their score. 
To evaluate the task, we introduce \bench{}, a multi-venue corpus of reviewer
threads: exchanges between one reviewer and a paper's authors. It spans six
conference families and separates engaged threads, which provide observed
follow-ups and recoverable score-update labels for supervision and evaluation, from silent threads, which
characterize the target deployment setting.

Existing AI-assisted peer-review systems are built primarily as end-to-end LLM generators producing review text or 
quality scores \citep{chang2025treereview,darcy2024marg,gao2025reviewagents,zhu2025deepreview,taechoyotin2025remor,zeng2025reviewrl,idahl2025openreviewer}.
Applied directly to silent-reviewer assistance, they treat the whole review--rebuttal exchange as a 
single classification problem without showing which concerns the rebuttal actually resolved, making the reasoning opaque and uninspectable.
However, author-reviewer discussion is inherently structured: each reviewer concern creates a specific obligation on the authors, 
and a rational score update should depend on whether the rebuttal meets each obligation in turn.
Classical argumentation theory \citep{toulmin1958uses,walton2008argumentation} 
captures exactly this structure—a claim is challenged, a typed response answers the challenge, and the response is credited only after passing critical questions about target, grounding, and sufficiency.

Inspired by this view, we propose \dialogic{}, named for its \emph{dialogic} treatment of each reviewer concern as a structured exchange of charge, typed response, and critical questions. The method instantiates the critical-question mechanism per concern: the rebuttal's response is rated on three blinded judgment axes (validity, soundness, and sufficiency) before it counts as resolved.
We organize the resulting per-concern judgments into a \emph{burden ledger}, a structured table with one row per concern that records what the reviewer raised, how the rebuttal responded, and how each axis was scored.
The ledger supports both outputs. It is used to render the synthesized follow-up and to compute score-update prediction through a deterministic projection. 
Because each prediction is tied to specific ledger rows, the ledger also serves as an auditable reasoning trace.

In summary, this paper makes three contributions:
(i)~we formulate silent-reviewer assistance as a reviewer-thread-level prediction task;
(ii)~we release \bench{}, a large-scale multi-venue resource that supports evaluation and future supervised training for this task while also enabling empirical analysis of reviewer silence; and
(iii)~we propose \dialogic{}, an interpretable burden-ledger method that adjudicates reviewer concerns one by one before producing a follow-up and score-update prediction.
We hope this resource and baseline facilitate further work on rebuttal-conditioned review modeling and multi-round peer-review assistance.

%% file: sections/2_related_work.tex
\section{Related Work}

NLP approaches to peer review have concentrated on generating or critiquing reviews, 
constructing review corpora, and empirically characterizing reviewer engagement with author rebuttals.
However, this work assumes that reviewers engage with the author--reviewer discussion.
None of it addresses the silent-reviewer setting in which the author rebuttal is submitted but never acknowledged.

\paragraph{Review-assistance systems.}
A growing body of work uses LLMs to automate or assist the reviewing process. 
On the reviewer side, various systems are developed to generate or simulate review text from paper content, such as TreeReview~\citep{chang2025treereview}, MARG~\citep{darcy2024marg}, ReviewAgents~\citep{gao2025reviewagents}, DeepReview~\citep{zhu2025deepreview}, REMOR~\citep{taechoyotin2025remor}, ReviewRL~\citep{zeng2025reviewrl}, and OpenReviewer~\citep{idahl2025openreviewer}, AgentReview~\citep{jin2024agentreview}.
On the author side, APE~\citep{cheng2020ape} extracts argument pairs from review--rebuttal threads, and Paper2Rebuttal~\citep{ma2026paper2rebuttal} assists authors in drafting rebuttals. 
These systems focus on generating review or rebuttal text. However, they do not address the core of the silent-reviewer problem: determining which concerns a submitted rebuttal actually resolved and modeling how the reviewer's assessment would change accordingly.
\bench{} and \dialogic{} address this gap directly: a benchmark designed around reviewer-thread outcomes, 
and a method that adjudicates rebuttals one concern at a time.

\paragraph{Peer-review corpora.}
Existing peer-review corpora cover review generation (NLPeer~\citep{dycke2023nlpeer}, MOPRD~\citep{lin2023moprd}), 
paper-level decision prediction (PeerRead~\citep{kang2018peerread}), and rebuttal-discussion analysis (Re$^2$~\citep{zhang2025re2}, 
PeerQA~\citep{baumgartner2025peerqa}), 
but none of them releases the two reviewer-thread-level supervision signals required for silent-reviewer assistance: 
the reviewer's actual post-rebuttal follow-up $d$ and the recoverable score-update direction $\Delta s$ (Table~\ref{tab:related-corpora}).

\paragraph{Empirical studies of author rebuttals.}
A complementary line of work studies how rebuttals influence reviewer decisions. 
\citet{gao2019rebuttal} show that rebuttals can shift post-rebuttal outcomes, 
\citet{liu2024anchoring} use a randomized controlled trial to test whether reviewers anchor to their initial scores, 
and \citet{kargaran2025insights} provide a recent large-scale analysis of ICLR rebuttal dynamics. 
Together these studies motivate our setting by showing that rebuttals matter, 
reviewer updating is behaviorally non-trivial, and reviewer engagement is heterogeneous across threads.

\paragraph{Argumentation theory.}
Classical argumentation theory provides a natural framework for modeling review--rebuttal interaction.
Toulmin's model treats an argument as a claim supported by warrants and backing \citep{toulmin1958uses}, 
while Walton's dialogue theory and argumentation schemes formalize burdens of response, dialogue moves, 
and move-specific critical questions \citep{walton2008argumentation}.
Scientific reviewing has this structure: a reviewer criticism creates an obligation for the authors; 
the rebuttal attempts to meet it by providing evidence, refuting a premise, reinterpreting the concern,
pointing to existing text, or deferring a fix. \dialogic{} is inspired by this argumentation view.

%% file: sections/3_benchmark.tex
\section{The \bench{} Benchmark}
\label{sec:dataset}

\subsection{Task Formulation}
\label{sec:task-formulation}

A \emph{reviewer thread} is the exchange between a single reviewer and the authors of one manuscript: 
the manuscript, the initial review, the authors' rebuttal, and, if the reviewer returns, a post-rebuttal follow-up. 
Because each manuscript typically attracts multiple reviewers, one manuscript generates multiple reviewer threads. 
We represent a thread as $(p, r, a, d, \Delta s)$, where $p$ is the manuscript, $r$ the initial review, $a$ the author rebuttal, 
$d$ the post-rebuttal reviewer follow-up when observed, and $\Delta s \in \{\texttt{raise}, \texttt{keep}, \texttt{lower}\}$ the reviewer-level score update. 
Threads are \emph{engaged} when reviewers post a follow-up discussion $d$ after the rebuttal;
otherwise they are \emph{silent}.

We formulate \emph{silent-reviewer assistance} as a counterfactual prediction task. 
Given the observable triple $(p, r, a)$, a system produces:
(1)~a synthesized follow-up $\hat d$, estimating what the reviewer might have written after reading the rebuttal; and
(2)~a score-update prediction $\widehat{\Delta s}\in\{\texttt{raise},\texttt{keep},\texttt{lower}\}$, estimating the direction of the reviewer's score update. 
Throughout the paper we adopt a rationality assumption: 
a rational reviewer's post-rebuttal follow-up and score update are determined by the manuscript, the initial review, and the rebuttal $(p, r, a)$. 
Factors outside this input boundary, such as cross-reviewer discussion, private calibration, or even emotion during review 
are deliberately excluded from the prediction target.

\subsection{Construction and Supervision}
\label{sec:construction}

Silent-reviewer assistance is a reviewer-level counterfactual prediction task: the system must infer how a reviewer would have continued after reading an author rebuttal, given the manuscript and the initial review-rebuttal exchange.
As Table~\ref{tab:related-corpora} summarizes, existing peer-review corpora cover at most one piece of this picture; 
none jointly supplies, on engaged threads, both the post-rebuttal follow-up $d$ and the score-update direction $\Delta s$. 
\bench{} is constructed to provide these signals jointly for evaluation and supervision.


\begin{table}[t]
\centering
\small
\setlength{\tabcolsep}{1mm}
\begin{tabular}{@{}lrrrrr@{}}
\toprule
Venue & Papers & Threads & \shortstack{Engaged (\%)} & Acc. & Rej. \\
\midrule
ICLR 2021--2025 & 19.9k & 80.9k & 37.8k (46.7) & 7.2k & 9.5k \\
NeurIPS 2022--2024 & 7.6k & 35.7k & 24.0k (67.1) & 7.2k & 389 \\
COLM 2024--2025 & 717 & 3.2k & 2.2k (68.8) & 717 & 0 \\
CoRL 2021--2024 & 714 & 2.5k & 572 (22.7) & 714 & 0 \\
MIDL 2024--2025 & 134 & 435 & 199 (45.7) & 129 & 5 \\
AKBC 2019--2021 & 73 & 223 & 8 (3.6) & 73 & 0 \\
\midrule
\textbf{Total} & \textbf{29.1k} & \textbf{123.0k} & \textbf{64.7k (52.6)} & \textbf{16.1k} & \textbf{9.9k} \\
\bottomrule
\end{tabular}
\caption{\bench{} composition by venue. Counts of 1{,}000 or more are rounded to 0.1k.}
\label{tab:dataset-stats}
\end{table}

\bench{} contains 123{,}043 reviewer threads from 29{,}116 papers across six conference families spanning 2019--2025 (Table~\ref{tab:dataset-stats}).
Assembling it required a platform exposing the multi-round review cycle through a public API. 
OpenReview\footnote{\url{https://openreview.net}; 
data is accessible via its REST API at \url{https://api2.openreview.net}.} meets this requirement at the scale needed here. 
We crawled ICLR, NeurIPS, COLM, CoRL, MIDL, and AKBC releases with visible rebuttal phases, reconstructed reviewer threads,
and recovered $\Delta s$ for engaged threads when either score snapshots or explicit follow-up text made the direction observable.

\begin{table}[t]
\centering
\small
\setlength{\tabcolsep}{1mm}
\begin{tabular}{@{}>{\raggedright\arraybackslash}p{0.98in}ccccc@{}}
\toprule
Feature & RT & Re$^2$ & NLP & PR & PQA \\
\midrule
Review unit & \checkmark & partial & partial & partial & partial \\
Engaged/silent split & \checkmark & partial & --- & --- & --- \\
Follow-up $d$ & \checkmark & \checkmark & partial & --- & \checkmark \\
Thread $\Delta s$ & \checkmark & --- & --- & --- & --- \\
Paper decision & \checkmark & --- & partial & \checkmark & --- \\
Cross-venue & \checkmark & partial & partial & --- & --- \\
\bottomrule
\end{tabular}
\caption{Comparison across peer-review corpora. RT: \bench{}; NLP: NLPeer; PR: PeerRead; PQA: PeerQA.}
\label{tab:related-corpora}
\end{table}

\label{sec:label-recovery}%
Recovering $\Delta s$ requires more than crawling.
For ICLR~2023 engaged threads, we reconstruct $\Delta s$ directly from two dated OpenReview snapshots before and after the rebuttal period.
For other venues, the live API exposes only the final review state, so we recover directional labels from the reviewer's follow-up text 
$d$ using an LLM extractor with a four-way taxonomy:
\{\texttt{raise}, \texttt{keep}, \texttt{lower}, \texttt{skip}\}.
The \texttt{skip} class is essential: 
it routes non-directional acknowledgements and ambiguous replies away from the three directional labels rather than inflating \texttt{keep}.
Many reviewer follow-ups state the score movement explicitly or contain enough directional evidence to support high-precision extraction.
We therefore recover $\Delta s$ from $d$ via zero-shot prompting of LLMs (full protocol in Appendix~\ref{app:silver-protocol}). 
To validate the recovered labels, we sampled $100$ directional extractor outputs and had three independent annotators label them under the same four-way taxonomy. 
The extractor matched the unanimous human consensus on $98\%$ of cases, supporting the use of these labels as high-precision supervision.

%% file: sections/4_method.tex
\section{\dialogic{}: Burden-Tracked Dialogue Adjudication}
\label{sec:method}
Given $x=(p,r,a)$, an end-to-end LLM can directly generate a
reviewer follow-up $\hat{d}$ and predict a score update
$\widehat{\Delta s}$, but does not expose which reviewer concerns
were answered or why they should change the assessment. 
\dialogic{} replaces this monolithic step with a sequence of concern-level adjudications: 
each reviewer concern creates a burden on the authors, the rebuttal attempts to discharge it, 
and the system records whether the attempt succeeds.

This design follows classical argumentation theory \citep{toulmin1958uses, walton2008argumentation}, 
which models persuasive exchange as a structured back-and-forth. 
A claim is challenged; the respondent answers with a typed argumentative move; and the answer is credited only if it survives critical questions about whether it addresses the right issue, is grounded in evidence, and is sufficient to settle the dispute. 
The review--rebuttal exchange has the same structure.
A reviewer concern challenges the manuscript; the author response may provide new evidence, refute a premise, point to existing paper text, defer a fix, or fail to respond. 
A reviewer’s post-rebuttal update should therefore depend on which concerns it resolves, partially resolves, leaves open, or worsens.

\dialogic{} operationalizes this view through a single intermediate object, 
the \emph{burden ledger} $\mathcal{L}$, which contains $J$ rows, one per substantive reviewer concern.
For each concern, \dialogic{} formulates the corresponding author burden and aligns it with the relevant rebuttal response. It then evaluates that response using move-specific critical questions to determine the resulting burden state.
The follow-up $\hat d$, the audit report (RAR), 
and the score-update prediction $\widehat{\Delta s}$ are all read from the same $\mathcal{L}$, 
which makes them mutually consistent and traceable to the same set of per-concern verdicts.

\dialogic{} constructs $L$ in four conceptual stages:
\begin{equation}
x=(p,r,a)
\xrightarrow{\text{extract}} \mathcal{L}^{(1)}
\xrightarrow{\text{align}} \mathcal{L}^{(2)}
\xrightarrow{\text{adjudicate}} \mathcal{L}^{(3)}
\xrightarrow{\text{verify}} \mathcal{L}.
\label{eq:ledger-lifecycle}
\end{equation}
The stages identify reviewer burdens, align rebuttal and paper
evidence, assign concern-level verdicts, and verify the cited spans.
The implementation merges extraction and alignment into one
structured call.

\subsection{Burden Ledger Construction}
\label{sec:ledger-construction}
\label{sec:dialogic-notation}
\label{sec:dialogic-moves}

\dialogic{} represents the review--rebuttal exchange with a burden
ledger $L$ containing up to $J$ rows, one for each substantive
reviewer concern. Each row contains review-side, defense, and
adjudication fields:
\begin{equation}
\resizebox{0.98\columnwidth}{!}{$\displaystyle
\ell_j =
\left(
\underbrace{c_j,b_j,\kappa_j,\sigma_j}_{\text{review}};
\underbrace{m_j,q^a_j,q^p_j}_{\text{defense}};
\underbrace{V_j,S_j,F_j,\eta_j,\beta_j}_{\text{adjudication}}
\right)
$}
\label{eq:ledger-row}
\end{equation}
The three groups record what the reviewer challenged, how the
rebuttal responded, and whether that response discharged the
resulting burden.

\paragraph{Review-side fields.}
Both $c_j$ and $b_j$ are free-form text statements: $c_j$ preserves the reviewer's original concern, while $b_j$ reformulates it as the specific obligation that the authors must satisfy. \dialogic{} fixes $b_j$ before evaluating the rebuttal,
preventing the adjudication target from being reshaped around what
the response happens to address. The centrality label
$\kappa_j\in\{\text{headline},\text{supporting},\text{peripheral}\}$
records the concern's role in the review, while the severity label
$\sigma_j\in\{\text{blocking},\text{major},\text{minor}\}$ records
how consequential the concern would be if left unresolved.

\paragraph{Defense fields.}
For each fixed burden $b_j$, \dialogic{} identifies a relevant rebuttal
span $q^a_j$ and, when available, a supporting manuscript span
$q^p_j$. It also assigns a defense move $m_j$ from six categories: delivery (providing new evidence), refutation (challenging a reviewer premise), reinterpret (clarifying or correcting an interpretation), reference (pointing to existing manuscript text), deferral (promising a future revision), or silence (providing no responsive segment). The move type routes the row to a corresponding
critical-question rubric; for example, new evidence and a promised
future fix should not be judged by the same criteria. The complete
move definitions and move-specific critical questions appear in
Appendix~\ref{app:cq-catalogue}.

\paragraph{Adjudication fields.}
\dialogic{}
evaluates each aligned response along three axes. Validity
$V_j\in\{\text{full},\text{partial},\text{none}\}$ measures whether
the response addresses the fixed burden. Soundness
$S_j\in\{\text{high},\text{medium},\text{low},\text{broken}\}$
measures whether the response is grounded in the manuscript or
rebuttal. Sufficiency
$F_j\in\{\text{full},\text{partial},\text{none}\}$ measures whether
the response covers the burden's central content. A risk
flag $\eta_j$ records rebuttal-induced failures such as
contradictions, unsupported assertions, or newly exposed concerns.
In our implementation, the three axes and the risk flag
are filled by separate blinded sub-calls so that one judgment does
not condition directly on the others. Appendix~\ref{app:trace-impl}
provides the complete call structure and implementation details.

Then row's axis-wise judgments $(V_j, S_j, F_j)$ and risk flag $\eta_j$ are deterministically mapped into a burden state $\beta_j \in \{\texttt{backfired}, \texttt{unverifiable}, \texttt{discharged}, \texttt{unmet},\\
\texttt{partial}\}$ in priority order: (1) a severe risk flag (\texttt{contradiction} or \texttt{new\_concern}) yields \texttt{backfired}; (2) insufficient verifiable evidence within $(p, r, a)$ yields \texttt{unverifiable}; (3) full validity, full sufficiency, and at least medium soundness yield \texttt{discharged}; (4) none validity, none sufficiency, or broken soundness yields \texttt{unmet}; and (5) all remaining responses yield \texttt{partial}.
Keeping \text{unverifiable} distinct from negative verdicts and
\text{partial} distinct from \text{unmet} allows partial progress to
contribute to score projection while preserving auditability.

\paragraph{Evidence verification.}
The final construction pass verifies whether the recorded spans $q_j^a$ and $q_j^p$ appear verbatim in their cited sources after case and whitespace normalization, attaching a binary verification flag (yes/no) to each cited span as auxiliary metadata alongside row $l_j$ in $\mathcal{L}$ (omitted from Eq. (2) for brevity). The complete verification and ledger
assembly procedure is given in Appendix~\ref{app:trace-impl}.

\subsection{Reviewer Behavior Score Projection}
\label{sec:dialogic-aggregation}

We map the ledger to a directional score-update prediction (direction only, rather than numeric magnitude, since scoring scales vary across venues) via a deterministic projection $\Pi_{\text{score}}: \mathcal{L} \mapsto \hat{\Delta s} \in \{\text{raise}, \text{keep}, \text{lower}\}$. The projection follows three principles: (1) credit a rebuttal that substantially resolves the reviewer's original concerns, (2) penalize a rebuttal that introduces new problems, and (3) otherwise preserve the initial assessment.
Its weights and thresholds are fixed before evaluation, so every prediction is attributable to specific ledger rows 
(the full constants are in Appendix~\ref{app:aggregation-thresholds}).

\paragraph{Row-level adequacy.}
For each concern $j$, \dialogic{} first computes an adequacy score from the three adjudication axes:
\begin{equation}
Q_j = v(V_j)\,s(S_j)\,f(F_j),
\label{eq:utility}
\end{equation}
where $v(\texttt{full},\texttt{partial},\texttt{none})=(1,.5,0)$,
$s(\texttt{high},\texttt{medium},\texttt{low},\texttt{broken})=(1,.7,.3,0)$,
and $f$ follows $v$.
A row receives positive adequacy only when the response addresses the burden, 
has non-broken grounding, and provides at least partial coverage.
Because $Q_j$ is a product, a row achieves positive adequacy ($Q_j > 0$) if and only if the response is at least partially valid, non-broken in grounding, and partially sufficient. Using $Q_j$, we define two primary row-level indicators—namely, credible engagement $e_j$ and full discharge $d_j$—via two auxiliary conditions $A_j = \mathbb{1}[Q_j > 0]$ (positive adequacy) and $B_j = \mathbb{1}[\beta_j \in \{\text{discharged}, \text{partial}\}]$ (non-negative burden state): $e_j = \mathbb{1}[m_j \neq \text{SILENCE}] A_j B_j$ and $d_j = \mathbb{1}[\beta_j = \text{discharged}] A_j$. Intuitively, $e_j = 1$ requires the authors to actively respond with non-zero adequacy and without backfiring, whereas $d_j = 1$ requires full resolution of the concern.
The distinction allows partial but substantive answers to contribute evidence.

\paragraph{Thread-level update signals.}
The projection aggregates row-level states into thread-level signals:
{\footnotesize
\begin{align}
C &= \max_j \mathbf{1}[\eta_j\!\in\!\{\texttt{contradiction},\texttt{new\_concern}\}], \nonumber\\
D_{\mathrm{sev}} &= \textstyle\sum_j d_j\,\mathbf{1}[\sigma_j\!\in\!\{\texttt{blocking},\texttt{major}\}], \nonumber\\
P_{\mathrm{maj}} &= \textstyle\sum_j e_j\,\mathbf{1}[\sigma_j\!=\!\texttt{major}]\,\mathbf{1}[\beta_j\!=\!\texttt{partial}], \nonumber\\
E_{\mathrm{sev}} &= \textstyle\sum_j e_j\,\mathbf{1}[\sigma_j\!\in\!\{\texttt{blocking},\texttt{major}\}].
\label{eq:projection-statistics}
\end{align}}
Each statistic corresponds to an update route.
$C$ captures rebuttal-induced deterioration.
$D_{\mathrm{sev}}$ counts how many blocking or major burdens are fully discharged.
$P_{\mathrm{maj}}$ and $E_{\mathrm{sev}}$ capture cumulative progress when no single severe concern is fully discharged.

We combine the positive update signals into
\begin{equation}
\label{eq:positive-signal}
Z\!=\!\max\!\big\{\mathbf{1}[D_{\mathrm{sev}}{\geq}1],\,
\mathbf{1}[P_{\mathrm{maj}}{\geq}3],\,
\mathbf{1}[E_{\mathrm{sev}}{\geq}3]\big\}.
\end{equation}
The final prediction is
{\small
\begin{equation}
\Pi_{\mathrm{score}}(\mathcal{L})=
\begin{cases}
\texttt{lower} & C > 0, \\
\texttt{raise} & C = 0,\, Z > 0, \\
\texttt{keep}  & \text{otherwise}.
\end{cases}
\label{eq:deltas}
\end{equation}}

All weights and thresholds in $\Pi_{\mathrm{score}}$ are fixed before evaluation and are not tuned on benchmark labels.
This choice keeps $\widehat{\Delta s}$ traceable to ledger rows:
a \texttt{lower} prediction can be traced to a severe risk flag,
a \texttt{raise} prediction to discharged or cumulatively answered severe burdens,
and a \texttt{keep} prediction to the absence of either signal.

%% file: sections/5_evaluation.tex
\section{Experiments}
\label{sec:experiments}
\label{sec:evaluation}

\subsection{Setup}
\label{sec:setup}

\paragraph{Metrics.}
The silent-reviewer assistance task requires evaluating two outputs: how close the generated follow-up text is to the observed one, and how accurate the score-update prediction is.
\textbf{Follow-up generation (FG)} measures follow-up text quality by comparing the generated follow-up $\hat d$ to the observed reviewer follow-up $d$ using BertScore-F1 \citep{zhang2020bertscore} (semantic similarity), chrF++ \citep{popovic2017chrfpp} and ROUGE-L \citep{lin2004rouge} (lexical similarity); definitions are in Appendix~\ref{app:metric-dim1}.
\textbf{Score-update prediction (SUP)} measures the agreement between the predicted score update and the reviewer's actual decision.
$\Delta s$ is heavily skewed: reviewers rarely lower their score, and most either keep or raise it. Accuracy alone is therefore misleading.
We therefore additionally report Matthews correlation coefficient (MCC; \citealp{matthews1975mcc}), 
and per-class precision/recall for \texttt{raise}, \texttt{keep}, and \texttt{lower}.
Full metric definitions are in Appendix~\ref{app:metric-dim2}.

\paragraph{Baselines.}
We run three classes of baselines on the same input as \dialogic{}: 
trivial controls, direct and self-consistency LLM prompting, and five published review systems adapted to post-rebuttal continuation 
--- TreeReview~\citep{chang2025treereview}, AgentReview~\citep{jin2024agentreview}, MARG~\citep{darcy2024marg}, 
ReviewAgents~\citep{gao2025reviewagents}, and DeepReview~\citep{zhu2025deepreview}. 
Adaptation details are in Appendix~\ref{app:published-baselines}. 
The comparison shares Claude Haiku~4.5 \citep{anthropic2025claude45} across all LLM-using methods. 
Appendix~\ref{app:codex-backbone} reports results of other LLMs.

\paragraph{Evaluation set.}
We randomly sample split of \bench{} containing $n{=}1{,}467$ reviewer threads with
class distribution \texttt{raise}\,$508$ / \texttt{keep}\,$926$ / \texttt{lower}\,$33$ as the test set,
whose construction is in Appendix~\ref{app:split-details}.

\input{sections/tables/tab_main_mvrep_main}

\subsection{Main Results}
\label{sec:main-results}

Table~\ref{tab:main} reports follow-up generation and score-update prediction metrics on the test set.

\paragraph{Follow-up text.}
As shown in the FG columns, all methods produce follow-up text that is only weakly similar to the observed reviewer reply: 
baseline BertScore-F1 lies in $6.8$--$8.5$, chrF++ in $19.1$--$20.7$, and ROUGE-L in $9.6$--$11.6$.
This is understandable because real follow-ups are often brief and pragmatic: one reviewer may write a single sentence about raising a score, while another may restate a technical concern in detail.
As a result, n-gram and embedding similarity impose a low ceiling even when a 
generated follow-up captures the correct unresolved burden. 
We therefore treat FG as a reference measure for textual plausibility and use SUP as the main discriminative comparison between methods.
Nevertheless, \dialogic{} attains the highest mean on all three FG metrics: BertScore-F1 ($10.45$, clearly above the next-best baseline AgentReview at $8.44$ and well outside its $\pm0.16$ run-to-run std), chrF++ ($21.47$, narrowly above Direct LLM at $20.72$), and ROUGE-L ($12.85$, clearly above the next-best baseline Direct LLM at $11.57$).
The margin is smallest on chrF++, likely because chrF++ is sensitive to character-level overlap with domain terms and rebuttal terminology that Direct LLM tends to copy directly (which reviewers also frequently echo in brief replies), whereas \dialogic{} synthesizes its follow-up from the structured burden ledger rather than copying rebuttal phrasing verbatim.

\paragraph{Score update prediction.}
The Random-uniform-3 trivial baseline reaches $32.5\%$ accuracy on this skewed label space,
which serves as a lower bound for meaningful prediction.
The LLM-only and agentic baselines land in $40.2$--$55.2\%$, indicating they capture some information beyond the class prior.
\dialogic{} achieves the highest accuracy ($64.9\%$, $+9.7$ over the strongest accuracy baseline, Self-consistency Persona at $55.2\%$) and the highest MCC ($+22.0$, $+9.5$ over the strongest MCC baseline, Self-consistency Temp-SC at $+12.5$).
This is consistent with the architectural claim of \dialogic{}: 
per-concern adjudication captures a structural signal that direct prompting and inference-time ensembling do not.

\paragraph{Summary.}
With minor setting specific adaptation, existing agentic review systems produce unsatisfactory results on the silent-reviewer assistance task. 
\dialogic{} tries to address silent-reviewer assistance through the logic of argument and rebuttal, which improves clearly over existing adapted methods, 
but it is still far from being deployed in the real-world setting.
This remaining gap shows that silent-reviewer assistance is still far from solved and that \bench{} provides a challenging testbed for future work.

\input{sections/tables/tab_rar_partA}
\input{sections/tables/tab_rar_partB}
\subsection{Human Evaluation}
\label{sec:rar-human-eval}

Because \dialogic{} derives both its follow-up text and score-update prediction from the burden ledger, the quality of the ledger rows is critical to overall reliability. To verify whether the extracted concerns, rewritten burdens, defense moves, and severity labels accurately reflect the review-rebuttal exchange, we conduct a human expert evaluation.
To check this, we draw an area-stratified sample from the test set: 
$21$ papers, $7$ from each of three research areas (multi-agent / game-theoretic RL; object detection and segmentation; 
empirical analysis of LLM behaviour), with two engaged threads per paper. 
The sample contains $42$ threads and $209$ charge-level units. 
For each row, we run an LLM-as-judge annotator and a human expert annotator in parallel; 
the full schema and decision guide are in Appendix~\ref{app:dim3-protocol}.

Each annotator rates four fields on a three-way scale
(\texttt{correct} / \texttt{partial} / \texttt{wrong}): whether the extracted
charge faithfully expresses something the reviewer wrote, whether the burden
correctly identifies what the authors would have needed to establish, whether
the move type matches the rebuttal segment cited, and whether the severity
label is correct. Each row is annotated independently by an LLM judge and
by a human expert.
Table~\ref{tab:rar-partA} shows that both annotators rate each field as correct on most rows,
and all four fields jointly correct on most charge-level units,
These results indicate that the burden ledger is a faithful representation of the review--rebuttal exchange.

We then evaluate the RAR at the thread level using the same sample.
Each annotator rates the RAR in three granularities: whether it covers every major concern in the review (\emph{coverage}),
whether the first-listed charge is the right one to focus on (\emph{prioritisation}),
and whether they would act on it directly, only after a spot-check, or not at all (\emph{trust}).

Table~\ref{tab:rar-partB} shows that the RAR covers the major reviewer concerns on most threads, 
the first-listed charge usually serves as an acceptable headline, and the most common trust verdict is ``act with a spot-check''.
This pattern matches the intended deployment mode: the RAR is useful as a structured spot-check aid for human experts.

\subsection{Component Ablation}
\label{sec:main-ablation-components}

\dialogic{} replaces direct LLM prompting with a structured concern ledger and a multi-component projection (\S\ref{sec:method}).
This subsection decomposes the projection into a per-component ablation and asks how much of \dialogic{}'s gain over Direct~LLM is attributable to each component.

All ablations are \emph{post-hoc re-aggregations} of \dialogic{} ledgers used in Table~\ref{tab:main}.
Each ablation runs the modified projection rule on the existing per-charge $(V,S,F,\eta,\sigma,\beta,m)$ records and recomputes the prediction.
Acc / MCC are reported as mean$\pm$std over the three runs on the same test set used throughout \S\ref{sec:experiments}.

\input{sections/tables/tab_main_ablation_components}

\input{sections/tables/tab_main_hws_disagree}

Every projection component except the risk-flag route carries detectable signal:
removing one component collapses MCC by $10$--$15$ points and accuracy by $23$--$35$ points (Table~\ref{tab:main-ablation-components}).
Most ablations drive performance back to within a few MCC points of the no-ledger Direct~LLM baseline.
The largest drop comes from removing the severity gate, showing that the reviewer's own blocking/major severity signal is central to the projection.
Forcing any adjudication axis to a neutral value also causes a large drop, indicating that the joint per-axis structure is necessary.
By contrast, the risk-flag $\to$ \texttt{lower} path changes MCC by only $-0.5$ because it fires rarely on this test set; we keep it because it remains useful in the audit trail for surfacing self-undermining rebuttals.

\subsection{Reviewer Rationality Analysis}
\label{sec:main-hws-analysis}

Scholarly peer review is expected to be rational, but reviewers'
internal belief states are unobservable. We therefore test a weaker
implication: reviewers facing similar papers, concerns, and author
responses should produce more consistent score updates. Specifically,
we conduct a \emph{concern-matched disagreement analysis}, measuring
whether review pairs with more similar concerns agree more often on
$\Delta s$.

\bench{} contains $n{=}86{,}028$ same-paper reviewer pairs with
corresponding $\Delta s$ decisions. We measure review similarity in
two ways: paragraph-level lexical similarity, defined as the maximum
TF-IDF cosine similarity across paragraph pairs
\citep{sparck1972tfidf}, and review-level semantic similarity, defined
as the cosine similarity between $384$-dimensional
\texttt{all-MiniLM-L6-v2} embeddings
\citep{reimers-2019-sentence-bert,wang2020minilm}. The latter captures
conceptually similar concerns even when their wording differs.
Table~\ref{tab:main-hws-disagree} reports disagreement rates across
increasing similarity thresholds.

Two observations follow from Table~\ref{tab:main-hws-disagree}. 
First, disagreement remains high even among pairs whose reviews are highly similar.
Second, the disagreement rate does \emph{not} decrease as similarity grows.
Thus, observed score updates are not determined by $(p,r,a)$ alone;
they also reflect reviewer-specific thresholds, prior beliefs,
calibration habits, and local discussion dynamics outside the task
input. Persistent disagreement under closely matched concerns further
suggests that $\Delta s$ contains substantial behavioral noise beyond
the observable evidence. Rather than fitting reviewer-specific idiosyncrasies, a silent-reviewer assistant should isolate how the rebuttal addresses the stated concerns. \dialogic{} targets this evidence-driven component through burden tracking and score projection.

%% file: sections/tables/tab_main_mvrep_main.tex
\begin{table*}[!t]
\newcommand{\spm}[1]{\,($\pm#1$)}
\centering
\small
\setlength{\tabcolsep}{1mm}
\begin{tabular}{@{}lccccc rrr@{}}
\toprule
\multirow{2}{*}{\textbf{Method}} & \multicolumn{3}{c}{\textbf{Follow-up text generation}} & \multicolumn{2}{c}{\textbf{Score update prediction}} & \multicolumn{3}{c}{\textbf{Per-class Precision/Recall (\%)}} \\
\cmidrule(lr){2-4} \cmidrule(lr){5-6} \cmidrule(lr){7-9}
 & BertScore-F1 & chrF++ & ROUGE-L & Accuracy & MCC & Raise & Keep & Lower \\
\midrule
\multicolumn{9}{l}{\emph{Trivial baselines}} \\
Always-raise          & -- & -- & -- & $34.6$\spm{0.0} & ${+}0.0$\spm{0.0} & 34.6/100.0 & 0.0/0.0 & 0.0/0.0 \\
Always-keep           & -- & -- & -- & $63.1$\spm{0.0} & ${+}0.0$\spm{0.0} & 0.0/0.0 & 63.1/100.0 & 0.0/0.0 \\
Random-3              & -- & -- & -- & $32.5$\spm{0.3} & ${+}0.2$\spm{1.0} & 34.3/33.3 & 63.4/31.7 & 2.7/41.4 \\
\midrule
\multicolumn{9}{l}{\emph{LLM-only baselines}} \\
Direct LLM            & $8.28$\spm{0.06} & $20.72$\spm{0.01} & $11.57$\spm{0.02} & $40.2$\spm{0.3} & ${+}8.2$\spm{0.6} & 42.6/39.4 & 66.2/39.5 & 5.2/\textbf{70.7} \\
Self-cons.\ (Temp)    & $8.08$\spm{0.89} & $19.78$\spm{0.36} & $11.32$\spm{0.15} & $53.9$\spm{0.3} & ${+}12.5$\spm{0.5} & 40.2/\textbf{61.7} & \textbf{69.6}/51.3 & \textbf{50.0}/7.1 \\
Self-cons.\ (Persona) & $7.63$\spm{0.92} & $19.59$\spm{0.28} & $11.24$\spm{0.07} & $55.2$\spm{0.3} & ${+}12.0$\spm{0.2} & 41.0/54.7 & 68.7/57.3 & 5.6/3.0 \\
\midrule
\multicolumn{9}{l}{\emph{Agentic peer-review baselines}} \\
TreeReview            & $7.59$\spm{0.06} & $19.31$\spm{0.08} & $\phantom{0}9.97$\spm{0.07} & $46.7$\spm{0.1} & ${+}7.6$\spm{0.6} & 41.7/50.1 & 66.2/46.1 & 1.1/7.1 \\
AgentReview           & $8.44$\spm{0.05} & $19.63$\spm{0.09} & $10.35$\spm{0.02} & $49.3$\spm{0.9} & ${+}9.6$\spm{0.8} & 42.7/47.9 & 67.4/51.5 & 2.0/11.1 \\
MARG                  & $7.45$\spm{0.36} & $19.45$\spm{0.08} & $\phantom{0}9.99$\spm{0.13} & $51.0$\spm{0.9} & ${+}2.9$\spm{1.0} & 39.2/28.8 & 63.8/64.9 & 0.4/2.0 \\
ReviewAgents          & $7.96$\spm{0.16} & $19.68$\spm{0.10} & $10.22$\spm{0.13} & $52.7$\spm{1.2} & ${+}2.4$\spm{1.7} & 39.8/26.3 & 63.3/69.0 & 0.0/0.0 \\
DeepReview            & $6.76$\spm{0.12} & $19.13$\spm{0.07} & $\phantom{0}9.59$\spm{0.07} & $52.2$\spm{0.7} & ${+}1.8$\spm{1.0} & 38.2/28.5 & 63.2/67.1 & 0.0/0.0 \\
\midrule
\multicolumn{9}{l}{\emph{Our method (\textsc{Dialogic})}} \\
\textbf{\dialogic{}} & \textbf{10.45}\spm{0.16} & \textbf{21.47}\spm{0.06} & \textbf{12.85}\spm{0.04} & $\mathbf{64.9}$\spm{1.3} & $\mathbf{{+}22.0}$\spm{2.9} & \textbf{54.2}/39.4 & 69.1/\textbf{81.5} & 8.9/2.0 \\
\bottomrule
\end{tabular}
\caption{Main results on the test set of \bench{}. Entries report mean (std).}
\label{tab:main}
\end{table*}

%% file: sections/tables/tab_rar_partA.tex
\begin{table}[t]
\centering
\small
\setlength{\tabcolsep}{1mm}
\begin{tabular}{@{}l*{6}{r}@{}}
\toprule
& \multicolumn{3}{c}{\textbf{LLM}} & \multicolumn{3}{c}{\textbf{Human}} \\
\cmidrule(lr){2-4}\cmidrule(lr){5-7}
Variable & correct & partial & wrong & correct & partial & wrong \\
\midrule
Charge & 95.2\% & 3.8\% & 1.0\% & 93.3\% & 5.3\% & 1.4\% \\
Burden & 88.5\% & 10.5\% & 1.0\% & 96.2\% & 2.9\% & 1.0\% \\
Move & 95.2\% & 4.3\% & 0.5\% & 81.8\% & 16.8\% & 1.4\% \\
Severity & 82.3\% & 15.8\% & 1.9\% & 66.5\% & 32.5\% & 1.0\% \\
\midrule
\textbf{All correct} & \multicolumn{3}{c}{68.4\%} & \multicolumn{3}{c}{53.1\%} \\
\bottomrule
\end{tabular}
\caption{Intermediate-variable validation.}
\label{tab:rar-partA}
\end{table}

%% file: sections/tables/tab_rar_partB.tex
\begin{table}[t]
\centering
\small
\setlength{\tabcolsep}{1mm}
\begin{tabularx}{\columnwidth}{@{}>{\raggedright\arraybackslash}X >{\raggedright\arraybackslash}X rr@{}}
\toprule
Dimension & Outcome & \textbf{LLM} & \textbf{Human} \\
\midrule
Coverage of reviewer concerns & complete & $83.3\%$ & $76.2\%$ \\
  & partial            & $9.5\%$ & $11.9\%$ \\
  & missed major       & $7.1\%$ & $11.9\%$ \\
\midrule
Headline prioritization & match & $69.0\%$ & $64.3\%$ \\
  & acceptable         & $19.0\%$ & $21.4\%$ \\
  & mismatch           & $11.9\%$ & $14.3\%$ \\
\midrule
Trust in RAR & act directly & $7.1\%$ & $7.1\%$ \\
  & act with spot-check& $85.7\%$ & $81.0\%$ \\
  & do not trust       & $7.1\%$ & $11.9\%$ \\
\midrule
\multicolumn{2}{l}{Faithful evidence rate (thread-level mean)} & $75.3\%$ & $84.0\%$ \\
\bottomrule
\end{tabularx}
\caption{RAR utility evaluation.}
\label{tab:rar-partB}
\end{table}

%% file: sections/tables/tab_main_ablation_components.tex
\begin{table*}
\centering
\footnotesize
\setlength{\tabcolsep}{4pt}
\begin{tabularx}{\textwidth}{@{}>{\raggedright\arraybackslash}X r@{\,$\pm$\,}l r@{\,$\pm$\,}l r r@{}}
\toprule
\textbf{Configuration} & \multicolumn{2}{c}{\textbf{Acc}} & \multicolumn{2}{c}{\textbf{MCC}} & \textbf{$\Delta$Acc} & \textbf{$\Delta$MCC} \\
\midrule
Direct LLM          & $40.4$ & $0.2$  & ${+}8.6$ & $0.3$  & ${-}24.5$ & ${-}13.4$ \\
\textbf{\dialogic{} full} (\S\ref{sec:method} spec, all components on)  & $\mathbf{64.9}$ & $\mathbf{1.3}$  & $\mathbf{{+}22.0}$ & $\mathbf{2.9}$  & ---         & ---         \\
\midrule
\multicolumn{7}{l}{\emph{Per-axis adjudication} (\S\ref{sec:method})} \\
$\;\;-$ validity axis $V$ (force $V_j{=}\texttt{partial}\;\forall j$)             & $40.3$ & $0.3$  & ${+}9.1$  & $1.6$  & ${-}24.6$ & ${-}12.9$ \\
$\;\;-$ sufficiency axis $F$ (force $F_j{=}\texttt{partial}\;\forall j$)         & $42.2$ & $0.3$  & ${+}10.3$ & $1.1$  & ${-}22.7$ & ${-}11.7$ \\
$\;\;-$ soundness axis $S$ (force $S_j{=}\texttt{medium}\;\forall j$)            & $39.4$ & $0.3$  & ${+}12.0$ & $0.3$  & ${-}25.5$ & ${-}10.0$ \\
\midrule
\multicolumn{7}{l}{\emph{State derivation}} \\
$\;\;-$ risk-flag $\to$ \texttt{lower} path (set $C{=}0\;\forall$ threads)        & $64.6$ & $1.1$  & ${+}21.5$ & $3.0$  & ${-}0.3$  & ${-}0.5$ \\
\midrule
\multicolumn{7}{l}{\emph{Score projection} (Eqs.~\ref{eq:utility}--\ref{eq:deltas})} \\
$\;\;-$ severity gate $[\sigma_j\in\{\texttt{blocking},\texttt{major}\}]$ (count all $\sigma$ equally)& $29.9$ & $0.8$  & ${+}7.4$  & $1.4$  & $\mathbf{-35.0}$ & $\mathbf{-14.6}$ \\
\bottomrule
\end{tabularx}
\caption{Component ablation of \dialogic{} on the test set of \bench{}.}
\label{tab:main-ablation-components}
\end{table*}

%% file: sections/tables/tab_main_hws_disagree.tex
\begin{table*}
\centering
\small
\setlength{\tabcolsep}{3pt}
\begin{tabular}{lrrr@{\hskip 4pt}lrrr}
\toprule
\multicolumn{4}{c}{\emph{Paragraph-level TF-IDF max similarity}} & \multicolumn{4}{c}{\emph{Review-level Sentence-BERT cosine similarity}} \\
\cmidrule(lr){1-4}\cmidrule(lr){5-8}
Threshold & Pairs & Disagree & $95\%$ CI & Threshold & Pairs & Disagree & $95\%$ CI \\
\midrule
lexical similarity $\ge 0.20$ & $13{,}015$ & $36.6\%$ & $[35.8, 37.4]$ & review-level similarity $\ge 0.60$ & $14{,}808$ & $38.0\%$ & $[37.3, 38.8]$ \\
lexical similarity $\ge 0.25$ & $6{,}825$  & $35.6\%$ & $[34.5, 36.8]$ & review-level similarity $\ge 0.65$ & $10{,}585$ & $37.8\%$ & $[36.9, 38.7]$ \\
lexical similarity $\ge 0.30$ & $3{,}400$  & $35.3\%$ & $[33.7, 36.9]$ & review-level similarity $\ge 0.70$ & $6{,}566$  & $38.0\%$ & $[36.9, 39.2]$ \\
lexical similarity $\ge 0.35$ & $1{,}815$  & $37.7\%$ & $[35.5, 39.9]$ & review-level similarity $\ge 0.75$ & $3{,}541$  & $40.1\%$ & $[38.5, 41.7]$ \\
lexical similarity $\ge 0.40$ & $1{,}033$  & $38.8\%$ & $[35.8, 41.8]$ & review-level similarity $\ge 0.80$ & $1{,}575$  & $42.6\%$ & $[40.2, 45.0]$ \\
lexical similarity $\ge 0.45$ & $594$      & $42.1\%$ & $[38.1, 46.1]$ & review-level similarity $\ge 0.85$ & $668$      & $47.3\%$ & $[43.5, 51.1]$ \\
\bottomrule
\end{tabular}
\caption{$\Delta s$ disagreement among review pairs for the same paper on the cross-venue pool of \bench{}.}
\label{tab:main-hws-disagree}
\end{table*}

%% file: sections/7_conclusion.tex
\section{Conclusion}
We introduced silent-reviewer assistance as a reviewer-thread-level prediction problem: given a paper, an initial review, and the author response, 
the goal is to anticipate how a reviewer who does not re-engage might update their assessment.
To support this setting, we release \bench{}, 
a large multi-venue benchmark of review--rebuttal exchanges with observed follow-ups and recoverable score-update labels.
We further proposed \dialogic{}, an argumentation-theoretic method that adjudicates each reviewer concern through a fixed critical-question rubric and an auditable burden ledger.
Empirically, \dialogic{} outperforms strong prompting and agentic baselines on the test set.
Overall, the benchmark and \dialogic{} provide a starting point for studying rebuttal-conditioned review dynamics, 
supervised follow-up generation, and multi-round reviewer assistance.

%% file: supplementary/supplementary.tex
\twocolumn[{
  \begin{center}
    {\LARGE\bfseries When the Reviewer Goes Silent, Who Answers the Rebuttal?\par}
    {\large\bfseries Technical Supplementary \par}
    \medskip
  \end{center}
  \bigskip
}]

\appendix
\setcounter{table}{0}
\setcounter{figure}{0}
\setcounter{equation}{0}
\renewcommand{\thetable}{S\arabic{table}}
\renewcommand{\thefigure}{S\arabic{figure}}
\renewcommand{\theequation}{S\arabic{equation}}

\input{sections/A_appendix}

%% file: supplementary/sections/A_appendix.tex
\section*{Appendix Table of Contents}

{\small\noindent
\begin{tabularx}{\linewidth}{@{}lXr@{}}
\S\ref{app:benchmark-details} & \textbf{Benchmark Details} & \pageref{app:benchmark-details} \\[2pt]
\enspace\S\ref{app:benchmark-card} & \enspace Dataset Card & \pageref{app:benchmark-card} \\
\enspace\S\ref{app:dataset-stats} & \enspace Dataset Statistics & \pageref{app:dataset-stats} \\
\enspace\S\ref{app:silver-protocol} & \enspace LLM Label-Extraction Protocol & \pageref{app:silver-protocol} \\
\enspace\S\ref{app:task-difficulty} & \enspace Cross-Venue Disagreement & \pageref{app:task-difficulty} \\[4pt]
\S\ref{app:method-details} & \textbf{Method Details} & \pageref{app:method-details} \\[2pt]
\enspace\S\ref{app:trace-impl} & \enspace \dialogic{} Implementation & \pageref{app:trace-impl} \\
\enspace\S\ref{app:aggregation-thresholds} & \enspace Score-Projection Constants & \pageref{app:aggregation-thresholds} \\
\enspace\S\ref{app:cq-catalogue} & \enspace Critical-Question Catalogue & \pageref{app:cq-catalogue} \\
\enspace\S\ref{app:verdict-projection} & \enspace Burden-State and Audit Taxonomy & \pageref{app:verdict-projection} \\
\enspace\S\ref{app:baseline-details} & \enspace Baseline Implementations & \pageref{app:baseline-details} \\[4pt]
\S\ref{app:eval-details} & \textbf{Evaluation Details} & \pageref{app:eval-details} \\[2pt]
\enspace\S\ref{app:metric-defs} & \enspace Automatic Metric Definitions & \pageref{app:metric-defs} \\
\enspace\S\ref{app:dim3-protocol} & \enspace Human RAR Evaluation Protocol & \pageref{app:dim3-protocol}\\
\enspace\S\ref{app:codex-backbone} & \enspace Cross-Backbone Reproduction & \pageref{app:codex-backbone} \\
[4pt]
\S\ref{app:ai-tools} & \textbf{The Use of AI Tools in This Research} & \pageref{app:ai-tools} \\[2pt]
\S\ref{app:ethics} & \textbf{Ethical Considerations} & \pageref{app:ethics} \\[2pt]
\S\ref{app:limitations} & \textbf{Limitations} & \pageref{app:limitations} \\
\end{tabularx}
}

\section{Benchmark Details}
\label{app:benchmark-details}

This appendix provides the details needed to reproduce and interpret the benchmark and method claims in the main paper.
Appendix~\ref{app:benchmark-card} documents the scope, provenance, supervision signals, release format, and intended-use boundaries of \bench{}.
Appendix~\ref{app:dataset-stats} reports the corpus statistics, including official split construction, per-venue audit, discussion-round structure, score-update distribution, and engaged--silent selection analysis.
Appendix~\ref{app:silver-protocol} gives the full LLM label-extraction protocol for recovering directional score-update labels from reviewer follow-up text outside ICLR~2023.

\subsection{Dataset Card}
\label{app:benchmark-card}

This section serves as the dataset card for \bench{}. 
It follows the structure of \emph{Datasheets for Datasets}~\citep{gebru2021datasheets}, adapted to a peer-review benchmark, and records the thread-level scope, engaged/silent split, supervision sources, provenance, and intended-use boundaries summarized in Section~\ref{sec:construction}.

\subsubsection{Motivation}
\textbf{Purpose.} 
\bench{} was created to support research on \emph{silent-reviewer assistance} (Section~\ref{sec:task-formulation}). 
This task requires supervision at the reviewer-thread level: whether the reviewer returned after the rebuttal, what follow-up they wrote when they did return, and whether their score moved upward, stayed unchanged, or moved downward. 
A suitable benchmark must therefore provide an engaged/silent split, observed post-rebuttal follow-up text for engaged threads, recoverable score-update labels on an evaluation slice, and enough cross-venue coverage to separate concern-driven belief revision from venue-specific writing conventions.

\textbf{Out-of-scope uses.}
\bench{} is not designed as a general review-generation benchmark, a reviewer-quality assessment dataset, a paper-acceptance prediction dataset, or a tool for optimizing author rebuttal strategy. 
Methods from those adjacent areas can be adapted as baselines, but their native objective is different from the benchmark's target: adjudicating how a reviewer would respond after reading a rebuttal.

\textbf{Provenance.} The benchmark was constructed by the authors. All data sources are publicly accessible OpenReview pages from the listed venues; no private or non-public data is included.

\subsubsection{Composition}
\textbf{Instance unit.} Each instance is a \emph{reviewer thread}: the unit consisting of one initial review, one author rebuttal, optional reviewer continuation text, score metadata, and a link to the associated paper manuscript text $p$ (truncated body retained when the OpenReview PDF is publicly accessible; coverage rates per venue are reported in \S\ref{app:paper-coverage}). The unit is a thread (not a paper) because reviewers update their assessments independently and aggregating to the paper level before modelling collapses the heterogeneity that the task is designed to recover; paper text is shared across all threads of the same paper.

\textbf{Scale.} 123{,}043 reviewer threads across 29{,}116 papers, of which 64{,}725 (52.6\%) are engaged and 58{,}318 (47.4\%) are silent. Per-venue breakdown is given in Table~\ref{tab:dataset-stats}.

\textbf{Text fields.} Initial reviews and author rebuttals are typically several hundred words long; engaged-thread rebuttals tend to be longer than silent-thread rebuttals, while reviewer-side a~priori features ($s_0$, confidence, review length) are closely matched between the two pools (full distributional comparison in \S\ref{app:engaged-vs-silent-bias}).

\textbf{Sample boundary.} The dataset contains all reviewer threads from the venues listed in Table~\ref{tab:appendix-release-audit} for which a visible author rebuttal exists in the public OpenReview record. Threads without a rebuttal are excluded, since silent-reviewer estimation is not defined when there is no rebuttal to silence about.

\textbf{Per-instance fields.} 
Each record contains a unique \texttt{thread\_id}; \texttt{paper\_id}, \texttt{venue}, and \texttt{venue\_year}; pre-rebuttal score \texttt{s0} where available, normalized to a 1--10 scale; reviewer confidence \texttt{q0} where available; post-rebuttal score \texttt{s1} for the ICLR~2023 snapshot-recovered slice; \texttt{delta\_s\_snapshot}, computed directly from $(s_0,s_1)$ when both scores are observable; \texttt{delta\_s\_eval}, the directional label used for SUP evaluation when recoverable; \texttt{delta\_s\_source} $\in\{\texttt{snapshot},\texttt{llm},\texttt{missing}\}$; \texttt{engaged}; \texttt{review\_text}, \texttt{rebuttal\_text}, and \texttt{continuation\_text}; \texttt{paper\_decision}; and \texttt{paper\_acceptance\_track} where applicable.
For licensing reasons (Appendix~\ref{app:bc-distribution}), the released dataset distributes note IDs and processing scripts rather than redistributing verbatim OpenReview text.

\textbf{Targets.}
For thread-level evaluation, the target label is \texttt{delta\_s\_eval}$\in\{\texttt{raise},\texttt{keep},\texttt{lower}\}$. 
For ICLR~2023 engaged threads, this label is computed directly from dual archival snapshots and equals \texttt{delta\_s\_snapshot}. 
For engaged threads outside ICLR~2023, the live OpenReview API exposes only the final review state, so \texttt{delta\_s\_eval} is populated only when the LLM extractor returns a directional label from the reviewer follow-up text. 
Extractor outputs assigned to \texttt{skip} are excluded from directional SUP evaluation. 
For silent threads, \texttt{delta\_s\_eval} is missing by construction, because the deployment setting is precisely the case in which the reviewer did not reveal a post-rebuttal update.

\textbf{Structural missingness.}
Score-update supervision is structurally incomplete. 
For silent threads, no reviewer follow-up or post-rebuttal score update is observed. 
For engaged threads outside ICLR~2023, the final OpenReview state does not expose a dated pre-rebuttal score snapshot, so direct score differencing is unavailable. 
We therefore separate directly observed snapshot labels from LLM-extracted evaluation labels, and we report the extraction protocol and validation separately in Appendix~\ref{app:silver-protocol}. 
Reviewer identifiers are intentionally redacted; author identities are not included in the released metadata, although they may be recoverable from public OpenReview paper IDs.

\textbf{Known noise sources.} (1)~Score normalisation across venues uses each venue's published rubric to map to a 1--10 scale; some loss occurs for venues with non-uniform anchor descriptions. (2)~$\Delta s$ derivation from $(s_0, s_1)$ codes sub-component revisions without headline change as \texttt{keep}; about 0.3\% of ICLR-2023 engaged threads have ambiguous score history. (3)~Engagement detection classifies a thread as \texttt{engaged} if the reviewer posts any non-empty content after the rebuttal; about 5\% of engaged threads contain only formulaic phrases (a substantive-engagement filter at $\ge 50$ words is provided as supplementary metadata). (4)~Crawler artifacts affect $\sim$0.4\% of threads with stray HTML; a cleaning pipeline is released. (5)~Resubmitted papers across adjacent venues are flagged in metadata; the test split uses paper-disjoint sampling.

\textbf{Sensitive content.} OpenReview pages for the included venues are publicly accessible without authentication; no confidential data is included. The reviewer- and rebuttal-text fields contain natural-language critique, including occasional sharp language; we do not filter for tone, since the benchmark must reflect real review dynamics.

\subsubsection{Collection process}
\textbf{Acquisition.} All data was collected from the public OpenReview platform via its public API (v1 and v2 as available), between October 2023 and February 2026. The collection pipeline is open-source and parameterised by venue. For the ICLR 2023 calibration slice we additionally use a dated archival snapshot from 2022-11-05 to recover scores prior to the rebuttal phase; the post-rebuttal snapshot is the final state on the live API.

\textbf{Reconciliation.} Threads are reconstructed by linking review notes to their parent paper, then to author replies (rebuttals), then to subsequent reviewer replies, using OpenReview's \texttt{replyto} field. $\Delta s$ recovery (ICLR 2023 only) cross-references the reviewer's score in the 2022-11-05 archival snapshot against the score in the final snapshot.

\textbf{Sampling.}
\bench{} first separates reviewer threads into \texttt{engaged} and \texttt{silent} pools. 
Engaged threads contain an observed reviewer follow-up after the rebuttal; silent threads define the target deployment setting but have no observed follow-up or score-update label. 
Within the engaged pool, directional $\Delta s$ supervision is recovered either from ICLR~2023 score snapshots or from the LLM extraction protocol in Appendix~\ref{app:silver-protocol}. 
The fixed $1{,}467$-thread test set is sampled from these labelled engaged threads, with class distribution \texttt{raise}~$508$ / \texttt{keep}~$926$ / \texttt{lower}~$33$. 
All remaining labelled engaged threads are available for supervised model development, calibration, or additional validation, provided that any method evaluated on the fixed test set removes paper overlaps with the test-set papers.

\textbf{Ethical review.}
The study uses publicly accessible OpenReview records and does not collect non-public personal information. 
Reviewer names or identifiers exposed in OpenReview metadata are redacted in the released metadata. 
We do not attempt to infer reviewer identity, demographics, seniority, or institutional affiliation.

\subsubsection{Preprocessing}
The pipeline performs HTML stripping of OpenReview rich-text fields (preserving paragraph breaks); score normalisation to a 1--10 scale per venue rubric; engagement classification; $\Delta s$ derivation for ICLR 2023 engaged threads; and reviewer-name redaction. The crawler outputs raw API responses alongside processed records, so users can re-derive any preprocessing decision from the source. Preprocessing software is released with the benchmark.

\subsubsection{Recommended uses and misuse}
\label{app:bc-uses}
\textbf{Primary intended use.} Silent-reviewer assistance: generating reviewer-style follow-ups, predicting score-update direction, and auditing rebuttal adjudication. Secondary uses supported by the design include engagement prediction, calibration-method research on small-supervision regimes, and cross-venue reviewing-style transfer studies.

\textbf{Use cases for which this benchmark is \emph{not} appropriate.} (1)~Replacing reviewers or Area Chairs: \dialogic{} and any method built on \bench{} is a \emph{decision support} tool, not a decision rule. (2)~Identifying or profiling individual reviewers: any attempt to re-identify reviewers (e.g., by author-style analysis of redacted text) is misuse. (3)~Author-side rebuttal optimisation that targets predicted reviewer behaviour: methods that score rebuttals against \dialogic{}'s predicted $\Delta s$ to maximise predicted raise probability would game the imputation, shift the review process from substantive engagement to model-targeting, and likely degrade the benchmark itself if widespread. (4)~Training general-purpose review-generation systems without venue-specific calibration: the reviewer-style distribution is dominated by ICLR/NeurIPS conventions and may transfer poorly. (5)~Inference about what reviewers \emph{should} do: \bench{} captures what reviewers did, not what they should have done.

\textbf{Recommended-use guide.}
\emph{Evaluating a new silent-reviewer assistance method.} Use the fixed test set as the primary automatic evaluation set. Report FG follow-up metrics and SUP score-update metrics, including per-class precision/recall so that behaviour on the rare \texttt{lower} class remains visible. If the method produces an adjudication artifact, evaluate it separately against a concern-level annotation protocol rather than collapsing it into the score-update label. If a method trains on \bench{} data, use only labelled engaged threads outside the fixed test-set ID list, report whether the supervision comes from snapshot-recovered or LLM-recovered labels, and confirm paper-disjointness from the test set programmatically.
\emph{Extending the benchmark.} Verify the new venue exposes either dated snapshots for $\Delta s$ recovery or at minimum paper-level decisions and engaged/silent classification. Use the same engagement classification rule and the same score normalisation. Submit extensions as separate versions (e.g., v1.1) that incorporate v1.0 unchanged.

\subsubsection{Distribution and license}
\label{app:bc-distribution}

\textbf{Release format.} The benchmark is distributed as three artifacts: (i)~\emph{metadata records} in JSONL (one record per thread containing \texttt{thread\_id}, \texttt{paper\_id}, \texttt{venue}, OpenReview note IDs, $s_0$, $s_1$ where available, $\Delta s$ label and recovery method (snapshot-recovered or LLM-extracted), engagement flag, decision label); (ii)~\emph{pre-computed split and subset files} for the fixed test set, the ICLR~2023 snapshot-recovered test subset, the engaged/silent partition, and the labelled engaged pools by recovery source; (iii)~\emph{processing pipeline} (Python crawler + preprocessing scripts) that reconstructs verbatim text from OpenReview note IDs.

\textbf{License per component.} Metadata records, splits, and processing scripts are released under \textbf{CC-BY 4.0}. 
Raw review, rebuttal, follow-up, and paper text is not redistributed by us. 
Users reconstruct text from public OpenReview note IDs using the released crawler, and the reconstructed text remains governed by the OpenReview and venue-specific terms under which it was originally posted. 
We therefore license only the metadata records, split files, annotations created by us, and processing scripts.

\textbf{Hosting and access.} The repository is hosted on GitHub (de-anonymised at acceptance) with a permanent DOI assigned via Zenodo. No registration, login, or API key is required to download metadata or scripts; OpenReview itself does not require authentication for the included venues.

\textbf{Retraction policy.} If a paper is retracted from OpenReview after our release, we mark the thread as retracted in metadata and remove it from active splits at the next versioned release; we do not retroactively edit prior released versions.

\subsubsection{Known limitations and biases}
\label{app:bc-limitations}
\textbf{Venue-mix bias.}
The corpus is ICLR-heavy, and the official test set is also substantially shaped by the ICLR~2023 snapshot-recovered slice. 
Because engagement rates, score-update priors, and review-writing conventions vary across venues,
published comparisons should report per-venue or per-slice results when sample size permits.

\subsubsection{Maintenance}
The benchmark is maintained by the paper authors under semantic versioning. 
Version~1.0.0 corresponds to the release described in this paper. 
Minor versions may add new venues, repair metadata errors, or update crawlers for OpenReview API changes without modifying existing split membership; major versions may change benchmark structure and will be documented separately.
Community-reported data-quality issues and venue extensions will be tracked through the public repository after de-anonymization.

\subsection{Dataset Statistics}
\label{app:dataset-stats}

The card above describes \bench{}'s scope and intended use; this section gives the quantitative profile of the corpus.
We report the split construction (\S\ref{app:split-details}), the per-venue audit that underlies the family-level aggregates in Table~\ref{tab:dataset-stats} (\S\ref{app:paper-coverage}), the discussion-round distribution motivating the single-pass formulation (\S\ref{app:discussion-rounds}), the score-update distribution by initial-score level (\S\ref{app:score-update-distribution}), and a selection-bias analysis comparing engaged versus silent threads on four thread-level observables (\S\ref{app:engaged-vs-silent-bias}).

Several downstream analyses operate on different filtered subsets of \bench{}.
Table~\ref{tab:bench-subsets} summarises these subsets so that the counts referenced throughout the paper can be cross-referenced from a single place.

\begin{table}[h]
\centering
\small
\setlength{\tabcolsep}{4pt}
\resizebox{\columnwidth}{!}{%
\begin{tabular}{lrl}
\toprule
\textbf{Subset} & \textbf{$n$} & \textbf{Definition / use} \\
\midrule
All threads               & $123{,}043$ & Benchmark scale; Table~\ref{tab:dataset-stats}. \\
Engaged threads           & $64{,}725$  & Reviewer posts at least one follow-up. \\
Silent threads            & $58{,}318$  & Reviewer posts no follow-up; target deployment pool. \\
ICLR~2023 snapshot-labelled engaged & $4{,}966$ & Engaged threads with gold $\Delta s$ from dual snapshots. \\
Silver-attempted          & $58{,}077$  & Non-ICLR-2023 engaged threads with extractable follow-up text (Table~\ref{tab:silver-per-venue}). \\
LLM-recovered directional engaged & $46{,}703$ & Non-ICLR-2023 engaged threads with directional extracted $\Delta s$; \texttt{skip} excluded. \\
Labelled engaged pool      & $51{,}669$  & Engaged threads with directional $\Delta s$: $4{,}966$ snapshot-recovered + $46{,}703$ LLM-recovered. \\
Discussion-round analyzable & $57{,}618$ & Engaged threads with same-reviewer post-rebuttal reply (Table~\ref{tab:discussion-rounds}). \\
Score-observed            & $24{,}991$  & Threads with both $s_0$ and $\Delta s$ available (Figure~\ref{fig:score-update-by-level}). \\
Same-paper reviewer pairs & $86{,}028$  & Used in the cross-reviewer disagreement analysis. \\
Test set                  & $1{,}467$   & Fixed held-out FG/SUP evaluation split. \\
Non-test labelled engaged & $50{,}202$  & Labelled engaged threads outside the test-set ID list; paper-overlap filtering is required for trained systems evaluated on the test set. \\
\bottomrule
\end{tabular}}
\caption{Subsets of \bench{} referenced in the paper.}
\label{tab:bench-subsets}
\end{table}

\subsubsection{Split Construction}
\label{app:split-details}

\bench{} separates the benchmark population from the supervision available for evaluation and model development.
At the corpus level, every reviewer thread is assigned to one of two engagement states.
A thread is marked \texttt{engaged} if the reviewer posts a follow-up after the author rebuttal, and \texttt{silent} otherwise.
Among the $123{,}043$ reviewer threads in \bench{}, $64{,}725$ are engaged and $58{,}318$ are silent.
Silent threads define the target deployment setting for silent-reviewer assistance, but they do not contain an observed reviewer follow-up $d$ or an observed score-update label $\Delta s$.
They are therefore used to characterize the deployment population and engagement bias, not for automatic FG or SUP evaluation.

Score-update supervision is available only within the engaged pool, and it comes from two recovery sources.
For ICLR~2023, we recover gold score-update labels by comparing each reviewer's score in a pre-rebuttal archival snapshot with the final OpenReview state.
This yields $4{,}966$ engaged threads with directly observed $\Delta s$ labels.
For engaged threads outside ICLR~2023, the live OpenReview API exposes only the final review state, so direct score differencing is unavailable.
We therefore recover directional labels from reviewer follow-up text using the LLM extraction protocol in Appendix~\ref{app:silver-protocol}.
The extractor is applied to $58{,}077$ non-ICLR-2023 engaged threads; after excluding invalid outputs and follow-ups assigned to \texttt{skip}, $46{,}703$ threads remain in the LLM-recovered directional pool.

The official test set is a held-out sample from these labelled engaged threads.
It contains $n{=}1{,}467$ reviewer threads with class distribution \texttt{raise}~$508$ / \texttt{keep}~$926$ / \texttt{lower}~$33$.
The test set concatenates two source-specific sub-pools:
\begin{itemize}[leftmargin=*,topsep=2pt,itemsep=1pt]
\item an \textbf{ICLR~2023 snapshot-recovered sub-pool} of $788$ engaged threads, whose $\Delta s$ labels are recovered directly from dual archival snapshots;
\item an \textbf{LLM-recovered sub-pool} of $679$ engaged threads from the remaining venues, whose $\Delta s$ labels are extracted from reviewer follow-up text and restricted to the directional classes \{\texttt{raise}, \texttt{keep}, \texttt{lower}\}.
\end{itemize}
The two sub-pools are concatenated without additional class balancing, venue balancing, or post-hoc reweighting.
All main FG and SUP results in Section~\ref{sec:experiments} are reported on this fixed test set.

\paragraph{Observed distributional alignment.}
Although the two sub-pools are sampled independently from different recovery methods, their empirical class distributions land close to each other: every class in the combined test set is within $6$ percentage points of the ICLR~2023 reference distribution (raise $39.7\%$ vs.\ test set $34.6\%$; keep $57.6\%$ vs.\ $63.1\%$; lower $2.7\%$ vs.\ $2.2\%$). This is a post-hoc observation rather than a constructed property: it suggests that the LLM extractor and the snapshot recovery do not produce systematically different class priors over the engaged-thread populations from which we sampled.

\paragraph{Use of the labelled engaged pool.}
All labelled engaged threads outside the fixed test set are available for supervised model development, calibration, or additional validation, provided that users enforce paper-disjointness from the test set for any trained system they evaluate on it.
We do not single out ICLR~2023 as the only training source: snapshot-recovered and LLM-recovered labels represent different supervision qualities, and supervised studies should report which label sources they use.
The zero-shot \dialogic{} configuration in this paper does not train on any of these labelled threads.

\subsubsection{Per-Venue Audit}
\label{app:paper-coverage}

The main text aggregates venue families for readability; Table~\ref{tab:appendix-release-audit} gives the per-venue audit underlying those totals.

\begin{table*}[ht]
\centering
\small
\begin{tabularx}{\textwidth}{lrrrX}
\toprule
Venue & Threads & Engaged & Eng.\ \% & Notes \\
\midrule
ICLR 2021 & 9,289 & 1,912 & 20.6 & V1 API; 2,414 rebuttal papers with decisions. \\
ICLR 2022 & 9,153 & 4,417 & 48.3 & V1 API; 2,364 rebuttal papers with decisions. \\
ICLR 2023 & 13,656 & 4,966 & 36.4 & Primary clean slice; score-change supervision and decisions. \\
ICLR 2024 & 5,764 & 2,825 & 49.0 & 1,370 rebuttal papers with linked decisions; score history not recoverable. \\
ICLR 2025 & 43,087 & 23,655 & 54.9 & Largest release; 7,888 rebuttal papers with decisions. \\
NeurIPS 2022 & 10,302 & 5,726 & 55.6 & Decisions available (94.8\% accept). Score changes not recoverable. \\
NeurIPS 2023 & 15,159 & 12,041 & 79.4 & 3,393 rebuttal papers with heavily skewed decisions. \\
NeurIPS 2024 & 10,281 & 6,221 & 60.5 & 1,394 rebuttal papers with decisions (95.5\% accept). \\
COLM 2024 & 1,589 & 894 & 56.3 & Accept-only; intrinsic validation only. \\
COLM 2025 & 1,584 & 1,289 & 81.4 & Accept-only; highest engagement rate. \\
CoRL 2021 & 521 & 289 & 55.5 & Robotics venue; historically high engagement. \\
CoRL 2022 & 694 & 215 & 31.0 & Engagement declining. \\
CoRL 2023 & 559 & 68 & 12.2 & Sharp engagement drop. \\
CoRL 2024 & 747 & 0 & 0.0 & 100\% silent in the public release. \\
MIDL 2024 & 78 & 42 & 53.8 & Small but highly engaged. \\
MIDL 2025 & 357 & 157 & 44.0 & Moderate engagement. \\
AKBC 2019--21 & 223 & 8 & 3.6 & Effectively silent. \\
\midrule
\textbf{Total} & \textbf{123,043} & \textbf{64,725} & \textbf{52.6} & 6 families with visible author rebuttals, 2019--2025. \\
\bottomrule
\end{tabularx}
\caption{Full per-venue audit for \bench{}. Venues where OpenReview exposes only accepted papers support intrinsic validation but not paper-level accept/reject prediction.}
\label{tab:appendix-release-audit}
\end{table*}

\subsubsection{Discussion Rounds}
\label{app:discussion-rounds}

\dialogic{} treats each thread as a single $(p, r, a) \mapsto \hat d$ mapping: the author rebuttal $a$ is consumed as one block, and the system predicts one reviewer reply $\hat d$.
This formulation implicitly assumes that the discussion is essentially single-round: the bulk of the score-update signal is already in the first reviewer reply after the rebuttal, and any subsequent back-and-forth is rare enough to leave outside the formulation.
We verify that assumption by measuring how many discussion rounds engaged threads actually contain.

\paragraph{Round definition.}
Walking the chronological reply chain rooted at a reviewer's initial review, 
we group every maximal run of consecutive author messages into one \emph{author block}.
A \emph{round} is an author block that is followed by at least one same-reviewer message; 
consecutive same-reviewer messages attach to the current round rather than opening a new one.

\paragraph{Analyzable subset.}
A thread enters the analyzable set iff (i) the canonical pipeline marks it engaged (a reviewer post exists at or after the rebuttal time, recorded in the released \texttt{review\_threads.jsonl}) \emph{and} 
(ii) the same reviewer who wrote the initial review posts at least one such reply.
Threads engaged only via cross-reviewer talk---where a different reviewer or the area chair replied to this review, 
but the original reviewer did not---are excluded from the round denominator, since the round definition is reviewer-specific.
We aggregate over the $57{,}618$ analyzable threads in \bench{}'s five visible-rebuttal families used in the round analysis 
(a subset of the $64{,}725$ engaged threads in Table~\ref{tab:dataset-stats}); 
the per-family analyzable count is bounded above by the family's engaged count in Tables~\ref{tab:dataset-stats} 
and~\ref{tab:appendix-release-audit} for every family.

\begin{table}[t]
\centering
\footnotesize
\setlength{\tabcolsep}{4pt}
\begin{tabular}{lrrrr}
\toprule
\textbf{Family} & \textbf{Analyzable} & \textbf{1\,rd} & \textbf{2\,rd} & \textbf{3+\,rd} \\
\midrule
ICLR    & $32{,}727$ & $80.0\%$ & $15.3\%$ & $4.7\%$ \\
NeurIPS & $22{,}066$ & $84.9\%$ & $12.0\%$ & $3.1\%$ \\
COLM    &  $2{,}059$ & $91.0\%$ &  $7.6\%$ & $1.4\%$ \\
CoRL    &    $571$   & $88.6\%$ &  $8.1\%$ & $3.3\%$ \\
MIDL    &    $195$   & $80.0\%$ & $15.9\%$ & $4.1\%$ \\
\midrule
\textbf{Total} & $\mathbf{57{,}618}$ & $\mathbf{82.4\%}$ & $\mathbf{13.7\%}$ & $\mathbf{3.9\%}$ \\
\bottomrule
\end{tabular}
\caption{Distribution of discussion rounds across the analyzable engaged threads, by venue family.}
\label{tab:discussion-rounds}
\end{table}

\paragraph{Implication.}
Table~\ref{tab:discussion-rounds} shows that single-round discussions are the overwhelmingly modal case: 
$82.4\%$ of analyzable threads aggregate consist of exactly one author-block~$\to$~reviewer-reply exchange, 
and the multi-round tail of $\geq 2$-round discussions is $17.6\%$ (of which $\geq 3$-round is just $3.9\%$).
The reviewer's score-determining commitment thus already happens in their first reply for the great majority of threads.

\paragraph{Scope of \dialogic{} and future work.}
The method described in the main text, \dialogic{}, as well as all baselines, are designed and evaluated on the single-round setting, where
the system targets the first reviewer reply, which is both the dominant case and the one carrying the score-update commitment.
As the first method specifically designed for the silent-reviewer assistance task, 
addressing the single-round case is, in our view, a sufficient initial contribution: 
it covers $>80\%$ of the engaged regime and the entirety of the silent regime that \bench{} releases.
Extending \dialogic{} to the $\sim$$17.6\%$ multi-round tail is a natural and well-scoped follow-up that is left to future work.
We see this multi-round silent-reviewer setting as the most valuable next problem to formulate on top of \bench{}.

\subsubsection{Score-Update Distribution by Initial Score}
\label{app:score-update-distribution}

\begin{figure}[t]
\centering
\includegraphics[width=\columnwidth]{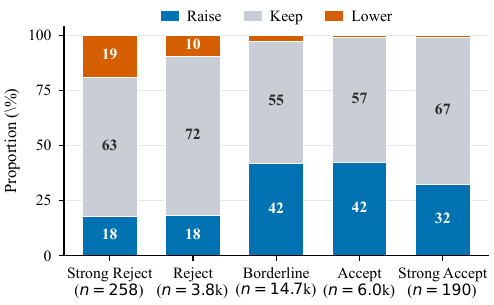}
\caption{$\Delta s$ distribution by initial-score level.}
\label{fig:score-update-by-level}
\end{figure}

The score update $\Delta s$ is the most compact observable signal of how a reviewer reacts after an author rebuttal. 
Under the silent-reviewer assistance formulation, systems are conditioned only on the manuscript, the initial review, and the rebuttal: $(p,r,a)$. 
Figure~\ref{fig:score-update-by-level} shows, however, that the observed human label is also correlated with the reviewer's pre-rebuttal score. 
This correlation should not be read as changing the task input boundary. 
Rather, it reveals one source of behavioral variation that a $(p,r,a)$-conditioned method cannot fully recover.

Across $24{,}991$ score-observed threads, \texttt{keep} dominates at every initial-score level, showing that most returning reviewers do not change their scores. 
When movement occurs, raise rates are highest around the borderline and weak-accept regions, where reviewers have both room and reason to move upward, and they fall at both extremes. 
These patterns indicate that the observed $\Delta s$ reflects not only rebuttal quality but also reviewer calibration and prior stance.

For silent-reviewer assistance, the implication is diagnostic rather than architectural. 
A method should adjudicate whether the rebuttal answers the concerns expressed in the initial review, but the resulting $\widehat{\Delta s}$ remains a support signal because part of the observed human update depends on factors outside $(p,r,a)$. 
This is why the benchmark reports follow-up generation, score-update prediction, and inspectable RAR traces together: the follow-up and RAR show the concern-conditioned reasoning, while the score-update label evaluates how far that reasoning aligns with observed reviewer behavior.

\subsubsection{Engaged vs Silent Selection Analysis}
\label{app:engaged-vs-silent-bias}

\bench{}'s evaluation set consists of engaged threads (the reviewer posted a follow-up after the rebuttal), but the eventual deployment target is silent threads (the reviewer did not).
A natural concern is that engaged and silent threads differ systematically along observable features, in which case method rankings obtained on the engaged pool would not transfer to the silent pool.
This subsection examines that concern by comparing engaged and silent threads on four thread-level observables.

\begin{table}[t]
\centering
\small
\setlength{\tabcolsep}{2pt}
\begin{tabular}{lrrr}
\toprule
\textbf{Feature} & \textbf{Engaged} & \textbf{Silent} & \textbf{$\Delta$} \\
\midrule
Initial score $s_0$ (median) & $6.0$ & $6.0$ & $0.0$ \\
Initial score $s_0$ (mean)   & $6.00$ & $6.06$ & $-0.06$ \\
Reviewer confidence (median) & $4.0$ & $4.0$ & $0.0$ \\
Reviewer confidence (mean)   & $3.68$ & $3.59$ & $+0.10$ \\
Review length (median words) & $436$ & $371$ & $+65$ \\
Review length (mean words)   & $501$ & $423$ & $+78$ \\
Rebuttal length (median words) & $805$ & $506$ & $+299$ \\
Rebuttal length (mean words)   & $1{,}012$ & $609$ & $+403$ \\
\bottomrule
\end{tabular}
\caption{Distributional comparison of engaged versus silent threads on four thread-level features in \bench{}.}
\label{tab:engaged-vs-silent}
\end{table}

\paragraph{Reviewer-side features are closely matched.}
The three features that describe the reviewer's a~priori state, namely the initial score $s_0$, the reviewer confidence, and the initial review length, have nearly identical distributions across the two pools (Table~\ref{tab:engaged-vs-silent}).
Median confidence is $4$ and median initial score is $6$ in both pools, with mean gaps of $0.10$ on the $1$--$5$ confidence scale and $0.06$ on the $1$--$10$ score scale; the median review length differs by $65$ words.
At the histogram level, the modal score band ($5$--$7$) and the modal confidence band ($3$--$4$) coincide between the two pools.

\paragraph{Venue-mix and temporal coverage overlap.}
Both pools draw from the same six conference families and the same $2019$--$2025$ time window (Table~\ref{tab:appendix-release-audit}); per-venue engagement rates vary, but every venue that contributes engaged threads also contributes silent threads.

\paragraph{Rebuttal length is the one large asymmetry.}
The main observable asymmetry is rebuttal length: engaged threads have substantially longer rebuttals than silent threads ($805$ vs.\ $506$ median words). 
This difference is a plausible selection effect and should be treated as a deployment-shift caveat. 
Longer rebuttals may contain more evidence for a system to adjudicate, while shorter rebuttals may lead to more \texttt{unmet} or \texttt{unverifiable} ledger rows. 
Accordingly, performance on engaged threads should be interpreted as evaluation on the observable proxy population, not as a guarantee of identical behavior on silent threads.

\paragraph{Conclusion.}
Engaged and silent threads in \bench{} differ on the author-side rebuttal length but are closely matched on the reviewer-side features ($s_0$, confidence, review length) and on venue and temporal coverage.
We therefore consider it reasonable to use the engaged pool as the evaluation set for silent-reviewer assistance methods that target the silent pool at deployment, with the caveat that the rebuttal-length asymmetry should be reported as a known generalisation factor when a method is deployed.

\subsection{LLM Label-Extraction Protocol}
\label{app:llm-score-recovery}
\label{app:silver-protocol}

For all venues other than ICLR 2023, the live OpenReview API exposes only the current review state,
making direct score recovery impossible.
We extract $\Delta s$ labels from engaged reviewers' follow-up texts using \texttt{gpt-5.4-mini} \citep{openai2026gpt54mini} via a 
structured-output prompt that returns a \texttt{\{label, confidence, rationale\}} triple.
The label space is \emph{four-way}: \{\texttt{raise}, \texttt{keep}, \texttt{lower}, \texttt{skip}\}.
The first three are reserved for follow-ups that \emph{explicitly} signal a directional update;
\texttt{skip} captures the large class of follow-ups that do not commit to any direction (pure thanks, 
clarifying questions, ambiguous tone).
This decreases the number of datapoints in \bench{} with recoverable $\Delta s$ labels, 
but it increases the precision of the recovered labels.

\paragraph{Per-venue extraction coverage.}
Table~\ref{tab:silver-per-venue} reports the per-venue breakdown across all 58{,}077 engaged-reviewer threads. 

\begin{table}[ht]
\centering
\small
\setlength{\tabcolsep}{3pt}
\resizebox{\columnwidth}{!}{%
\begin{tabular}{lrrrrrrr}
\toprule
Venue & Attempted & Valid & Cov. & Raise & Keep & Lower & Skip \\
\midrule
ICLR (non-2023) & 32{,}313 & 32{,}313 & 100.0\% & 33.0\% & 46.1\% & 3.0\% & 17.9\% \\
NeurIPS 22--24  & 23{,}264 & 22{,}409 &  96.3\% & 41.1\% & 36.2\% & 1.8\% & 21.0\% \\
COLM 24--25     &  1{,}812 &  1{,}812 & 100.0\% & 35.7\% & 61.6\% & 1.5\% &  1.2\% \\
CoRL 21--24     &    507   &    507   & 100.0\% & 35.1\% & 60.6\% & 2.2\% &  2.2\% \\
MIDL 24--25     &    175   &    175   & 100.0\% & 32.6\% & 63.4\% & 4.0\% &  0.0\% \\
AKBC 19--21     &      6   &      6   & 100.0\% &  0.0\% & 83.3\% & 0.0\% & 16.7\% \\
\midrule
\textbf{Total}  & \textbf{58{,}077} & \textbf{57{,}222} & \textbf{98.5\%} & \textbf{36.3\%} & \textbf{42.9\%} & \textbf{2.5\%} & \textbf{18.4\%} \\
\bottomrule
\end{tabular}}
\caption{Per-venue extraction coverage and $\Delta s$ distribution under the four-way \texttt{gpt-5.4-mini} prompt.}
\label{tab:silver-per-venue}
\end{table}

\paragraph{Comparison with ICLR 2023 snapshot-recovered distribution.}
The ICLR 2023 reference set encodes only directional updates from observed score changes,
so the cleanest comparison is against the LLM-extracted \emph{directional subset} (\texttt{raise}+\texttt{keep}+\texttt{lower} only,
with \texttt{skip} excluded). Table~\ref{tab:silver-vs-gold} reports both distributions on this subset.

\begin{table*}[ht]
\centering
\small
\setlength{\tabcolsep}{5pt}
\begin{tabular}{lrrrr}
\toprule
Recovery method & $n$ & Raise & Keep & Lower \\
\midrule
ICLR 2023 snapshot-recovered & 4{,}966 & 39.7\% & 57.6\% & 2.7\% \\
LLM-extracted directional subset & 46{,}703 & 44.4\% & 52.5\% & 3.1\% \\
\bottomrule
\end{tabular}
\caption{$\Delta s$ distribution on directional updates: LLM-extracted labels (\texttt{raise}+\texttt{keep}+\texttt{lower}, $\texttt{skip}$ excluded) vs.\ ICLR 2023 snapshot-recovered labels.}
\label{tab:silver-vs-gold}
\end{table*}

\paragraph{Design intent of the validation.}
The goal of the LLM extractor is to produce \emph{high-precision} labels for the benchmark's directional classes (\texttt{raise}, \texttt{keep}, \texttt{lower}), not to maximise the extractor's classification accuracy on every possible follow-up.
Ambiguous follow-ups, where the directional commitment is genuinely absent or readable in multiple ways, are the cases on which any text-only classifier (LLM or human) is most likely to disagree with itself or with another rater.
Routing those cases to \texttt{skip} removes them from the directional pool, leaving behind a subset on which the extractor's label is much more likely to be correct.
The human evaluation is therefore designed to verify the quality of \emph{this filtered directional output}, i.e., to check that the directional labels surviving the filter agree with what a careful human reader would assign.

\paragraph{Sample.}
We drew a random sample of $n{=}100$ follow-up texts from the LLM-extracted directional pool (\texttt{raise}+\texttt{keep}+\texttt{lower}, with \texttt{skip} excluded).
The realised class breakdown was $43$ \texttt{raise}, $54$ \texttt{keep}, and $3$ \texttt{lower}.
The aggregate four-way accuracy is the primary quantity we report.

\paragraph{Annotators and guideline.}
Three volunteer annotators, all current PhD students in ML with prior peer-review experience (each having served as a reviewer at $\geq\!1$ \*ARR or ML venue), independently labelled the sample.
The annotators were not authors of this paper and had no access to the extractor prompt, rationale, or output label during annotation.
Each annotator was given a one-page guideline defining the four labels:
\begin{itemize}[leftmargin=*,topsep=0pt,itemsep=0pt]
\item \texttt{raise}: the follow-up explicitly states or strongly implies the reviewer is increasing their score (e.g., ``I have raised my score'', ``the rebuttal addressed all my concerns and I support acceptance'').
\item \texttt{keep}: the follow-up explicitly states the score will not move (e.g., ``Thank you for the clarifications; I will keep my score'', ``I maintain my assessment''). Mere acknowledgement without a score-direction commitment is \emph{not} \texttt{keep}.
\item \texttt{lower}: the follow-up indicates dissatisfaction sufficient to justify reducing the score (e.g., ``the rebuttal did not address my main concern; I am lowering my score'').
\item \texttt{skip}: the follow-up does not commit to any of the three directional outcomes. This includes pure thanks, clarifying follow-up questions, mixed messages without a final direction, and the long tail of brief acknowledgement notes.
\end{itemize}
Annotators were instructed to use only the directional intent expressed in the text, not their own judgement of whether the score \emph{should} change.
The guideline emphasised that \texttt{skip} is the correct label whenever the directional commitment is absent or ambiguous; annotators were explicitly warned not to default to \texttt{keep} for ambiguous text.
This is the same quality-filter rule that the LLM extractor follows, applied here so that the human reference is consistent with the extractor's design intent: if a directional sample turns out to be too ambiguous for a careful human to commit on, the right verdict is that the extractor should not have committed on it either, and the case should have been routed to \texttt{skip}.

\paragraph{Result.}
The three annotators agreed unanimously on every one of the 100 samples (inter-annotator agreement $100\%$; Fleiss' $\kappa{=}1.0$), so the consensus human label is well-defined without further adjudication.
The extracted label matched the consensus human label on $98$ of $100$ cases ($98\%$ accuracy under the four-way taxonomy).
The two disagreements were both cases in which the extractor had assigned a directional label that human consensus judged insufficiently supported by the text and re-routed to \texttt{skip}: one case originally labelled \texttt{raise} and one originally labelled \texttt{keep}.
No \texttt{lower} prediction from the extractor was overturned by the human consensus.
The directional pool that flows into \bench{} is therefore $98\%$ consistent with the consensus of three independent human readers; the remaining $2\%$ are false-positive directional commitments that should ideally have been filtered into \texttt{skip}.

\paragraph{Case studies for each label.}
Table~\ref{tab:silver-examples} gives representative high-confidence ($\geq 0.95$) extractions from the four-way extracted pool. Each example pairs the verbatim follow-up text with the extractor's stated rationale. The contrast between \texttt{keep} and \texttt{skip} is the key behavioural change introduced by the four-way prompt: \texttt{keep} requires an explicit no-movement commitment, whereas \texttt{skip} captures the long tail of acknowledgements that previous protocols would have miscoded as \texttt{keep}.

\begin{table*}[ht]
\centering
\small
\renewcommand{\arraystretch}{1.25}
\begin{tabular}{p{0.06\textwidth} p{0.40\textwidth} p{0.46\textwidth}}
\toprule
Label & Reviewer follow-up (verbatim) & Extractor rationale \\
\midrule
\texttt{raise} &
\textit{``Thanks for the responses corresponding, most of my concerns are resolved, however, I still worried about the experiments on single type of spurious correlations. Thus, I will raised my rating just slightly (3 $\rightarrow$ 5).''} (ICLR 2025) &
The reviewer explicitly says ``I will raised my rating just slightly (3 $\rightarrow$ 5),'' which is a clear positive score-movement signal. \\[4pt]
\texttt{keep} &
\textit{``Thank you, authors, for addressing my previous concerns. I have one remaining question regarding potential side chain clashes\ldots Thank you! I believe all my questions have been addressed. This is a good quality of work, and I'll maintain my score of 6.''} (ICLR 2025) &
The decisive cue is explicit: ``I'll maintain my score of 6,'' which indicates no score change despite the reviewer saying their questions were addressed. \\[4pt]
\texttt{lower} &
\textit{``Thank you for your response and updating the paper. I agree with other reviewers that presentation and clarity still remains a challenge for the paper. I believe a deep sweep in writing the paper and clarifying the raised concerns can boost the paper. I reduced my score by 1 point.''} (ICLR 2024) &
The reviewer explicitly says ``I reduced my score by 1 point,'' which is a direct negative score-movement signal. \\[4pt]
\texttt{skip} &
\textit{``Thank you for having answered my questions. I think every point made in the authors' response should be made clear and mentioned in the paper, especially the part related to the use of neural networks. The fact that guarantees are limited when using dreamer should also be mentioned in the experimental section.''} (NeurIPS 2024) &
No explicit signal; the reviewer acknowledges the response and requests paper edits but makes no commitment to raise, keep, or lower the score. \\
\bottomrule
\end{tabular}
\caption{High-confidence ($\geq 0.95$) extractions illustrating each four-way outcome. The \texttt{keep}/\texttt{skip} distinction is the structural improvement over a three-way taxonomy: \texttt{keep} now requires an explicit no-movement commitment, while \texttt{skip} catches acknowledgement-only follow-ups that previously inflated the \texttt{keep} class.}
\label{tab:silver-examples}
\end{table*}

\subsection{Cross-Venue Disagreement}
\label{app:task-difficulty}
\label{app:hws-additional}

Section 5.5 reports the core reviewer-subjectivity experiment: 
same-paper reviewers with highly overlapping concerns still disagree on $\Delta s$ roughly 35--47\% of the time under the filtered concern-overlap analysis, 
while the unfiltered per-venue baseline ranges from 29.9\% to 61.9\%.
This section records the cross-venue label pool and the venue-level baseline disagreement rates, 
which are diagnostic rather than central to the main claim.

\paragraph{Cross-venue label pool.}
ICLR~2023 is the only \bench{} venue with directly observed pre/post-rebuttal score changes, 
so the ICLR~2023 portion of the analysis uses those snapshot-recovered labels directly.
For the cross-venue extension, 
we combine ICLR~2023 snapshot-recovered observations (including both engaged and silent threads) with the full up-to-date extracted pool from \S\ref{app:silver-protocol}, taking the snapshot-recovered label whenever it is available and otherwise the LLM-extracted label, without any heuristic fallback.
The resulting pool contains threads from multi-reviewer papers and same-paper reviewer pairs, drawn from the venues listed in Table~\ref{tab:appendix-release-audit}.
This is roughly twice the size of the earlier directional pool used in prior versions of this analysis; the conclusion is robust to this expansion.

\begin{table}[t]
\centering
\small
\setlength{\tabcolsep}{4pt}
\begin{tabular}{lrrr}
\toprule
Venue & Pairs & Disagree & $95\%$ CI \\
\midrule
COLM 2024      & $1{,}095$  & $39.8\%$ & $[36.9, 42.7]$ \\
COLM 2025      & $1{,}463$  & $46.5\%$ & $[44.0, 49.1]$ \\
CoRL 2021      & $244$      & $48.8\%$ & $[42.5, 55.0]$ \\
CoRL 2022      & $132$      & $50.0\%$ & $[41.5, 58.5]$ \\
ICLR 2021      & $1{,}010$  & $44.2\%$ & $[41.1, 47.2]$ \\
ICLR 2022      & $3{,}721$  & $56.5\%$ & $[54.9, 58.1]$ \\
ICLR 2023$^*$  & $15{,}574$ & $29.9\%$ & $[29.1, 30.6]$ \\
ICLR 2024      & $2{,}433$  & $45.5\%$ & $[43.5, 47.5]$ \\
ICLR 2025      & $27{,}289$ & $53.6\%$ & $[53.0, 54.2]$ \\
MIDL 2025      & $102$      & $43.1\%$ & $[33.5, 52.7]$ \\
NeurIPS 2022   & $4{,}616$  & $54.1\%$ & $[52.7, 55.6]$ \\
NeurIPS 2023   & $15{,}430$ & $61.9\%$ & $[61.1, 62.6]$ \\
NeurIPS 2024   & $12{,}854$ & $47.0\%$ & $[46.2, 47.9]$ \\
\midrule
\textbf{Combined} & $\mathbf{86{,}028}$ & $\mathbf{49.3\%}$ & $[48.9, 49.6]$ \\
\bottomrule
\end{tabular}
\caption{Baseline $\Delta s$ disagreement rate for all same-paper reviewer pairs in the up-to-date cross-venue pool. $^*$ICLR~2023 uses directly observed score changes; all other venues use LLM-extracted labels. Venues with fewer than 50 pairs are omitted from the per-row breakdown but contribute to the combined total.}
\label{tab:hws-venue}
\end{table}

The baseline disagreement rate varies sharply by venue, from $29.9\%$ in ICLR~2023 to $61.9\%$ in NeurIPS~2023.
ICLR~2023's lower rate is partly driven by the use of snapshot-recovered score deltas rather than LLM-extracted labels, and partly by structural features of that venue's review process (e.g., fewer reviewers per paper).
This variation confirms that venue norms and label-recovery method both matter, which is why the main text emphasizes the more controlled concern-matched result rather than the raw venue baseline.

\section{Method Details}
\label{app:method-details}

This appendix expands Section~\ref{sec:method}.
\S\ref{app:trace-impl}--\S\ref{app:verdict-projection} document the \dialogic{} implementation, score-projection constants, the critical-question catalogue, and the burden-state and audit taxonomy.
\S\ref{app:baseline-details} specifies the baselines used in the main comparison. Cross-backbone reproduction (\S\ref{app:codex-backbone}) is reported under Evaluation Details (Appendix~\ref{app:eval-details}).

\subsection{\dialogic{} Implementation}
\label{app:trace-impl}

\paragraph{Multi-pass blinded sub-calls.}
\dialogic{} is implemented as a sequence of LLM calls that progressively fill the burden ledger described in \S\ref{sec:dialogic-notation}, rather than a single end-to-end schema fill.
The pipeline issues three classes of LLM calls per thread:
(i) one \emph{Pass~A} call that reads $(p,r,a)$ and fills, in a single structured output, 
both the review-side burden fields $(c_j,b_j,\kappa_j,\sigma_j)$ and the defense-move metadata $(m_j,q^a_j,q^p_j)$ for $j=1,\ldots,J$. 
The conceptual \emph{extract} and \emph{align} stages of Eq.~\ref{eq:ledger-lifecycle} are merged here to avoid loading $(p,r,a)$ twice; 
the prompt still requires the model to identify charges before assigning defense moves, so the conceptual ordering is preserved at the prompt level.
(ii)~per-axis \emph{blinded sub-calls} (Passes~B/C/D/E) that, for each row $j$, dispatch four independent LLM calls to fill $V_j$, $F_j$,$S_j$, and $\eta_j$ respectively;
and (iii)~one \emph{follow-up rendering} call that takes the completed ledger rows and produces the synthesized reviewer follow-up $\hat d$.
The conceptual separation between burden identification and rebuttal assessment is preserved at the prompt level: the Pass~A system prompt instructs the model to identify the reviewer's charges from the review text, and the per-axis sub-calls are blinded to each other's outputs.
This preserves the direction of the dialogue: the review creates the burden, the rebuttal attempts to discharge it, and the adjudication stage evaluates that attempt.

\paragraph{Why multi-pass and blinded.}
Three properties motivate the decomposition rather than a single end-to-end schema fill:
\textbf{(1)~Per-axis blinding.} Issuing each critical question as its own sub-call prevents within-row leakage between LLM-judged axes: the model's choice of $V_j$ cannot anchor its choice of $F_j$, and the risk-flag judgement $\eta_j$ is decided without seeing the adequacy axes.
This blinding is what the ablation study forces away when $V$ or $F$ is fixed to \texttt{partial}, and the resulting collapse in MCC quantifies the value of the multi-pass adjudication.
\textbf{(2)~Per-row blinding.} Each row's adjudication sub-call sees only that row's burden and defence; this prevents the model from rationalising a low-adequacy verdict by appealing to a different concern that was already discharged, and keeps the per-row record auditable in isolation.
\textbf{(3)~Stage decoupling.} The burden is fixed before the per-axis adjudication calls see the aligned defense evidence.
This prevents the adjudicator from retro-fitting the charge list to what the rebuttal happens to answer, while retaining the efficiency of the merged Pass~A implementation.

\paragraph{Pipeline summary.} Algorithm~\ref{alg:dialogic} gives the full pipeline.

\begin{algorithm}[h]
\small
\caption{\dialogic{}: Burden-Tracked Dialogue Adjudication}
\label{alg:dialogic}
\KwIn{Thread $\mathbf{x}=(p,r,a)$.}
\KwOut{Ledger $\mathcal{L}$, RAR $\rho$, follow-up $\hat d$, label $\widehat{\Delta s}$.}
\tcp{Pass A: Charge extraction + defense alignment (merged into one call in implementation)}
$\{c_j,b_j,\kappa_j,\sigma_j,m_j,q^a_j,q^p_j\}_{j=1}^{J} \leftarrow \mathrm{LLM}_{\text{PassA}}(p, r, a)$\;
\tcp{Passes B/C/D/E: Per-axis blinded adjudication}
\For{$j = 1, \ldots, J$}{
    $V_j \leftarrow \mathrm{LLM}_{\text{CQ-V}}(b_j, m_j, q^a_j, q^p_j)$\;
    $S_j \leftarrow \mathrm{LLM}_{\text{CQ-S}}(b_j, m_j, q^a_j, q^p_j)$\;
    $F_j \leftarrow \mathrm{LLM}_{\text{CQ-F}}(b_j, m_j, q^a_j, q^p_j)$\;
    $\eta_j \leftarrow \mathrm{LLM}_{\text{CQ-}\eta}(b_j, m_j, q^a_j, q^p_j)$\;
    $\beta_j \leftarrow \texttt{burden\_state}(V_j, S_j, F_j, \eta_j)$ 
    $q^a_j,q^p_j \leftarrow \texttt{verify\_spans}(q^a_j,q^p_j;p,a)$ 
    $Q_j \leftarrow v(V_j)s(S_j)f(F_j)$; compute $e_j,d_j$ 
}
$\mathcal{L} \leftarrow \texttt{assemble\_ledger}(\text{row fields})$ \tcp*{\S\ref{sec:dialogic-notation}}
$(C,D_{\mathrm{sev}},P_{\mathrm{maj}},E_{\mathrm{sev}}) \leftarrow \texttt{compute\_thread\_counts}(\mathcal{L})$ \tcp*{Eq.~\ref{eq:projection-statistics}}
$\widehat{\Delta s} \leftarrow \Pi_{\mathrm{score}}(\mathcal{L})$ \tcp*{Eq.~\ref{eq:deltas}}
\tcp{Output realization from the completed ledger}
$\hat d \leftarrow \mathrm{LLM}_{\text{follow-up}}(\mathcal{L})$\;
$\rho \leftarrow \texttt{render\_RAR}(\mathcal{L})$\;
\Return $(\mathcal{L}, \rho, \hat d, \widehat{\Delta s})$\;
\end{algorithm}

\paragraph{Model and compute.}
Cross-backbone reproduction (\S\ref{app:codex-backbone}) uses \texttt{gpt-5.4-mini}. 
The multi-pass pipeline issues one combined ledger-construction call (Pass~A: charge extraction and defense alignment merged), four blinded adjudication LLM sub-calls per charge ($V_j$, $F_j$, $S_j$, and $\eta_j$). 
Adjudication sub-calls are parallelised across rows, so wall-clock time is dominated by the charge-extraction call and the slowest parallel adjudication batch rather than by the raw call count. 
The configuration uses no learned parameters: the adequacy encodings and count triggers in the projection (Eq.~\ref{eq:utility}--\ref{eq:deltas}, \S\ref{app:aggregation-thresholds}) are fixed in advance. 

\subsection{Score-Projection Constants}
\label{app:aggregation-thresholds}

The score projection in Eq.~\ref{eq:deltas} has no learned parameters and no per-venue calibration.
Its constants are the categorical-to-numeric adequacy encodings in Eq.~\ref{eq:utility} and the count triggers inlined in the \texttt{raise} branch of Eq.~\ref{eq:deltas}.

\paragraph{Adequacy encoding.}
Validity and sufficiency use the same ordinal scale, $\texttt{full}=1$, $\texttt{partial}=.5$, and $\texttt{none}=0$.
Soundness uses $\texttt{high}=1$, $\texttt{medium}=.7$, $\texttt{low}=.3$, and $\texttt{broken}=0$.
The product form makes a row receive positive engagement credit only when the response addresses the burden, is not evidentially broken, and has some sufficiency.

\paragraph{Count triggers.}
The positive coordinate $z_+$ activates when the rebuttal discharges at least one severe burden, partially answers at least three major burdens, or substantively engages at least three blocking/major burdens.
The negative coordinate $z_-$ activates only for severe risk flags such as contradiction or new concern.
These constants encode the reviewer-behavior assumption used throughout the paper: unresolved burdens alone usually imply \texttt{keep}, while explicit deterioration is the primary route to \texttt{lower}.
The threshold value $3$ for $P_{\mathrm{maj}}$ and $E_{\mathrm{sev}}$ was fixed before SUP evaluation.
It was chosen as a conservative count trigger over the charge-count distribution produced by the extractor, not by optimizing accuracy, MCC, or any function of $\Delta s$ labels.
Thus the projection has no learned parameters and no per-venue or per-split calibration.

\paragraph{Why not a learned aggregator?}
A natural alternative to the closed-form rule in Eq.~\ref{eq:deltas} would be to fit a classifier (e.g., logistic regression, gradient-boosted trees, or a small MLP) on the row-level features $(V_j, S_j, F_j, \eta_j, \sigma_j, \kappa_j)_{j=1}^{J}$ using $\Delta s$ supervision from the labelled engaged pool outside the fixed test split (\S\ref{app:split-details}). We deliberately do not, for reasons of evaluation scope rather than skepticism toward supervised aggregation.

All baselines compared against \dialogic{} in Table~\ref{tab:main}, namely Direct LLM, the two self-consistency variants \citep{wang2023selfconsistency}, and the five agentic peer-review systems \citep{chang2025treereview,darcy2024marg,gao2025reviewagents,zhu2025deepreview,jin2024agentreview}, operate in a zero-shot regime: none of them fits parameters on $\Delta s$ labels. The architectural gain that the main comparison aims to isolate is between (a) a single-pass LLM call and (b) the structured per-concern adjudication that \dialogic{} performs. If \dialogic{} alone exploited $\Delta s$ labels to learn an aggregator, the comparison would conflate the burden-ledger contribution with the gain from an extra supervised stage that the baselines do not have, and the apparent effectiveness of the architectural choice would be inflated. To keep the comparison architecture-against-architecture rather than architecture-plus-supervision against architecture, \dialogic{} is required to stand on its zero-shot projection alone.

The projection itself is intentionally a naive operationalisation of how a reviewer would read the burden ledger: 
new negative evidence routes to \texttt{lower}; 
discharging any severe objection or accumulating partial-or-better progress on multiple severe concerns routes to \texttt{raise}; 
otherwise \texttt{keep}. 
It shows that the projection is not driven by a single route, but it is clearly sensitive to the information the routes consume: 
removing the severity gate or flattening an adjudication axis removes much of the MCC gain.
Thus the evidence supports the burden-ledger design as a coupled architecture.

Studying supervised aggregators over the ledger, for example by distilling the ledger trace into a smaller reasoning model or by training a calibrated head on labelled engaged threads outside the fixed test split, is a natural next step and is consistent with the supervised-learning future work flagged in the Limitations section. We leave it to future work in which compute-matched supervised baselines can be included alongside \dialogic{} for a fair side-by-side comparison.

\subsection{Critical-Question Catalogue}
\label{app:cq-catalogue}

Table~\ref{tab:cq-catalogue} summarises the move-specific critical questions referenced from \S\ref{sec:dialogic-moves}; the remainder of this appendix expands each move with (i) its corresponding Walton argument scheme \citep{walton2008argumentation}, (ii) the full text of the critical questions (CQs) the LLM is instructed to answer, and (iii) the projection from CQ answers to the categorical judgements $(V_j, S_j, F_j)$ and risk flag $\eta_j$. The catalogue is fixed in advance and reused across all venues and runs; it is the only place where argumentation-scheme content enters the system.

\begin{table}[t]
\centering
\small
\setlength{\tabcolsep}{3pt}
\begin{tabular}{l p{0.66\linewidth}}
\toprule
\textbf{Move} & \textbf{Critical questions (abbreviated)} \\
\midrule
\textsc{delivery}    & Was evidence actually provided? Does it match the requested evidence? Is it central enough? \\
\textsc{refutation}  & Which reviewer premise is attacked? Is that premise necessary? Is the attack itself supported? \\
\textsc{reinterpret} & Is the reinterpretation warranted by paper text? Would the original reviewer reasonably accept it? \\
\textsc{reference}   & Does the referenced material exist? Is it findable? Does it cover the burden? \\
\textsc{deferral}    & Is the promised fix specific? Is the issue minor enough for deferral to be acceptable? \\
\textsc{silence}     & No responsive move; automatically maps to \texttt{unmet}. \\
\bottomrule
\end{tabular}
\caption{Move-specific critical questions. They convert the high-level Toulmin--Walton view into concrete checks over the paper and rebuttal. The full per-move CQ text and axis projections are given below.}
\label{tab:cq-catalogue}
\end{table}

\paragraph{\textsc{delivery} (Walton: \emph{argument from evidence to a hypothesis}).} The rebuttal supplies the requested experiment, derivation, ablation, or clarification.
\begin{itemize}[leftmargin=*,topsep=2pt,itemsep=1pt]
\item CQ1 (\emph{presence}). Is the requested content actually present in the rebuttal text, with a quotable span? $\to V_j$.
\item CQ2 (\emph{specification match}). Does the delivered content match the burden's \texttt{resolution\_specification}, or does it satisfy a weaker variant (e.g., a different baseline, a smaller-scale ablation)? $\to F_j$.
\item CQ3 (\emph{grounding}). Is the delivered content grounded in paper text, prior work, or new experimental evidence, rather than being asserted by the rebuttal alone? $\to S_j$.
\item CQ4 (\emph{centrality coverage}). Does the delivery address the core mechanism the charge calls into question, or only a peripheral instance? $\to F_j$.
\end{itemize}

\paragraph{\textsc{refutation} (Walton: \emph{counter-argument} / \emph{attacking a premise}).} The rebuttal attacks the implicit premise $\pi_j$ underlying the reviewer's charge.
\begin{itemize}[leftmargin=*,topsep=2pt,itemsep=1pt]
\item CQ1 (\emph{target identification}). Which premise of the charge is being attacked, and is that premise explicitly stated or implicit? $\to V_j$.
\item CQ2 (\emph{premise necessity}). Is the attacked premise actually necessary for the charge to hold, or can the charge survive without it? $\to F_j$.
\item CQ3 (\emph{attack support}). Is the counter-argument backed by paper text, cited prior work, or rebuttal-provided evidence? $\to S_j$.
\item CQ4 (\emph{residual concern}). After the attack succeeds, does a weakened but still substantive version of the reviewer's concern survive? $\to F_j$.
\end{itemize}

\paragraph{\textsc{reinterpret} (Walton: \emph{argument from verbal classification}).} The rebuttal argues that the reviewer misread the paper's actual claim.
\begin{itemize}[leftmargin=*,topsep=2pt,itemsep=1pt]
\item CQ1 (\emph{textual warrant}). Does the alternative reading have explicit grammatical support in the paper, or does it require a charitable rewriting? $\to V_j, S_j$.
\item CQ2 (\emph{reviewer reasonableness}). Was the reviewer's original reading itself a reasonable parse of the paper text? If yes, the burden is at most \texttt{partial} even if the reinterpretation is sound. $\to F_j$.
\item CQ3 (\emph{substantive resolution}). Does the reinterpretation resolve the underlying concern, or only relocate it to a different part of the paper? $\to F_j$.
\item CQ4 (\emph{scope-shrinking risk}). Does the reinterpretation effectively narrow the paper's claim in a way that undercuts its stated contribution? $\to \eta_j$ (\texttt{contradiction}).
\end{itemize}

\paragraph{\textsc{reference} (Walton: \emph{argument from position to know}, source variant).} The rebuttal points to existing paper content as already discharging the burden.
\begin{itemize}[leftmargin=*,topsep=2pt,itemsep=1pt]
\item CQ1 (\emph{existence}). Does the cited paper span actually exist at the indicated location? $\to S_j$.
\item CQ2 (\emph{findability}). Would a reasonable reviewer plausibly have located the cited content without the rebuttal pointer? $\to F_j$.
\item CQ3 (\emph{coverage}). Does the cited content discharge the burden's resolution requirement, or does it discuss a related but distinct point? $\to V_j, F_j$.
\item CQ4 (\emph{novelty leakage}). If the rebuttal claims the content was always present, is that claim consistent with the paper-as-submitted? $\to \eta_j$ (\texttt{unsupported}).
\end{itemize}

\paragraph{\textsc{deferral} (Walton: \emph{commitment to future action}).} The rebuttal promises future revision without current support.
\begin{itemize}[leftmargin=*,topsep=2pt,itemsep=1pt]
\item CQ1 (\emph{specificity}). How specific is the future commitment: a concrete plan (table, ablation, derivation) or a vague promise to consider? $\to V_j, F_j$.
\item CQ2 (\emph{legitimacy under severity}). Can a burden of this severity legitimately wait for a revision cycle, or does it block the current decision? Blocking-severity deferrals default to $F_j=\texttt{none}$. $\to F_j$.
\end{itemize}
By construction, \textsc{deferral} cannot reach $S_j=\texttt{high}$: a promise without delivery is at most medium-grounded.

\paragraph{\textsc{silence}.} There is no responsive rebuttal segment for $b_j$. By stipulation $V_j=\texttt{none}$, $S_j=\texttt{broken}$, $F_j=\texttt{none}$; no CQs are evaluated.

\paragraph{Risk-flag projection.} The risk flag $\eta_j$ is set independently of the CQ-driven $(V_j, S_j, F_j)$ judgements when the rebuttal exhibits any of: (a) self-contradiction with paper text (\texttt{contradiction}); (b) assertions unsupported by paper or rebuttal evidence (\texttt{unsupported}); (c) the rebuttal itself surfaces a new concern (\texttt{new\_concern}).

\subsection{Burden-State and Audit Taxonomy}
\label{app:verdict-projection}

The RAR evaluation compares \dialogic{} against concern verdicts drawn from a six-class taxonomy $\mathcal{V}$:
{\footnotesize
\begin{align*}
\mathcal{V} = \{\,
&\texttt{resolved\_by\_evidence}, \\
&\texttt{resolved\_by\_dispute}, \\
&\texttt{partially\_resolved}, \\
&\texttt{unresolved}, \\
&\texttt{unsupported\_rebuttal}, \\
&\texttt{unverifiable}\,\}.
\end{align*}}
Burden states $\beta_j$ are deterministically projected into $\mathcal{V}$ before scoring. The projection depends on the burden state, the risk flag, and the defense move type, where the last factor matters only for the \texttt{resolved\_by\_*} split. Table~\ref{tab:verdict-projection} gives the full mapping.

\begin{table}[t]
\centering
\footnotesize
\setlength{\tabcolsep}{3pt}
\renewcommand{\arraystretch}{1.15}
\resizebox{\columnwidth}{!}{%
\begin{tabular}{@{}llll@{}}
\toprule
\textbf{$\beta_j$} & \textbf{$\eta_j$} & \textbf{Move family} & \textbf{Verdict} \\
\midrule
\texttt{discharged}   & \texttt{none} & \textsc{delivery}, \textsc{reference}     & \texttt{resolved\_by\_evidence} \\
\texttt{discharged}   & \texttt{none} & \textsc{refutation}, \textsc{reinterpret} & \texttt{resolved\_by\_dispute} \\
\texttt{partial}      & \texttt{none} & any & \texttt{partially\_resolved} \\
\texttt{unmet}        & \texttt{none} & any & \texttt{unresolved} \\
\texttt{backfired}    & severe$^{*}$  & any & \texttt{unsupported\_rebuttal} \\
\texttt{unverifiable} & any           & any & \texttt{unverifiable} \\
\bottomrule
\end{tabular}%
}
\caption{Projection from the internal burden state $(\beta_j, \eta_j, m_j)$ to the six-class concern-verdict taxonomy $\mathcal{V}$ used in the RAR evaluation. The split between \texttt{resolved\_by\_evidence} and \texttt{resolved\_by\_dispute} is the only place where the defense move type enters the verdict directly; all other verdicts depend only on $\beta_j$ and $\eta_j$. 
$^{*}$score-severe risk flags are $\eta_j\!\in\!\{\texttt{contradiction},\texttt{new\_concern}\}$, matching Eq.~\ref{eq:deltas}. 
An \texttt{unsupported} flag is retained for audit and evidence-quality reporting but does not by itself activate the score-level lower branch.}
\label{tab:verdict-projection}
\end{table}

The projection has two design properties worth flagging.
First, the audit taxonomy distinguishes rebuttal-induced deterioration from weaker evidence-quality concerns. 
Rows with \texttt{contradiction} or \texttt{new\_concern} are score-severe: they can produce a \texttt{backfired} burden state and activate the lower branch of the score projection. 
Rows marked \texttt{unsupported} expose a citation or grounding problem in the RAR, but they do not by themselves count as new negative evidence for $\Pi_{\mathrm{score}}$. 
This separation keeps the audit layer more fine-grained than the score-update rule.
Second, \texttt{unverifiable} is a deliberate non-collapse class: if the paper PDF is unavailable or if the burden requires evidence outside $(p, r, a)$ to adjudicate, the system is required to abstain rather than guess.
This abstention behaviour is what the RAR \emph{faithful evidence rate} measures (\S\ref{app:metric-dim3}).
The projection is deterministic, fixed in advance, and not tuned post-hoc.

\subsection{Baseline Implementations}
\label{app:baseline-details}

The main experiments compare \dialogic{} against three classes of baselines: trivial controls, 
LLM-only baselines, and adapted agentic peer-review systems.
All non-trivial baselines consume the same input tuple $(p, r, a)$ used by \dialogic{} so that comparisons isolate the reasoning scaffold rather than input coverage.
LLM-only baselines, published agentic methods and \dialogic{} share the Claude Haiku~4.5 backbone.
For adapted review-generation systems, the original objective is not silent-reviewer assistance. 
We therefore preserve each method's high-level reasoning scaffold where possible, but replace its final instruction with the task output required here: a post-rebuttal reviewer-style follow-up and a three-way score-update prediction. 
This adaptation makes the comparison conservative: baselines receive the same task input and backbone as \dialogic{}, but do not receive the burden-ledger decomposition.

\paragraph{Trivial controls.}
Always-\texttt{raise}, always-\texttt{keep}, and random-uniform prediction establish the no-signal floor; a system that does not beat these baselines adds no usable signal beyond the class prior.

\paragraph{Direct LLM.}
The Direct LLM baseline sends $(p, r, a)$ to the backbone and asks for a follow-up text and a raise/keep/lower decision in a single call, with no intermediate ledger.
This baseline tests whether free-form LLM reasoning alone can substitute for explicit ledger structure.

\paragraph{Self-consistency baselines.}
Two self-consistency variants sample the Direct LLM call multiple times and take the majority vote, isolating whether the gap between Direct LLM and \dialogic{} can be closed by inference-time ensembling alone.
\emph{Temperature self-consistency} varies the decoding temperature across $T{\in}\{0.3, 0.7, 1.0\}$;
\emph{Persona self-consistency} fixes temperature and varies the system-prompt persona across strict, balanced, and generous reviewer profiles.

\paragraph{Published agentic methods.}
\label{app:published-baselines}
The five published agentic baselines were designed for initial-review generation rather than post-rebuttal continuation.
We therefore keep the input tuple fixed at $(p, r, a)$ across systems, where the paper text $p$ matches the input these systems were originally engineered to consume, and adapt only the reasoning scaffold:

\emph{TreeReview} \citep{chang2025treereview} decomposes review generation into a hierarchy of questions. We adapt it for continuation by conditioning the tree on the initial review and the author rebuttal, constraining the questions to concern resolution, and generating a reviewer follow-up from the leaf-node answers.

\emph{AgentReview} simulates the reviewing process with role-specific agents. We adapt it by giving one agent the reviewer role, another the rebuttal-assessor role, and a third the meta-reviewer role that synthesises the likely follow-up after reading the rebuttal.

\emph{MARG} \citep{darcy2024marg} distributes the task across specialist agents. We adapt it with a concern analyst, a rebuttal assessor, and a synthesis agent that turns the per-concern assessments into a reviewer continuation.

\emph{ReviewAgents} \citep{gao2025reviewagents} uses collaborative role-specific chain-of-thought reasoning. We adapt it by assigning paper, methodology, and synthesis roles over the same review--rebuttal input.

\emph{DeepReview} \citep{zhu2025deepreview} uses multi-stage structured analysis plus evidence retrieval. We mirror the stages with the same backbone used for every other baseline, while omitting any fine-tuning that would make the comparison budget- or training-inequivalent.
\section{Evaluation Details}
\label{app:eval-details}

Our evaluation separates automatic task metrics from human RAR assessment.
FG evaluates the generated reviewer follow-up $\hat d$ against the observed follow-up $d$ using BERTScore-F1, chrF++, and ROUGE-L.
SUP evaluates $\widehat{\Delta s}$ against the observed directional label using accuracy, MCC, and per-class precision/recall for \texttt{raise}, \texttt{keep}, and \texttt{lower}.
RAR quality is not reduced to an automatic score: it is evaluated by the human protocol in Appendix~\ref{app:dim3-protocol}, which reports per-field correctness for ledger rows and coverage/prioritisation/trust for complete RARs.
In addition, Appendix~\ref{app:codex-backbone} reports a cross-backbone reproduction sanity check.

\subsection{Automatic Metric Definitions}
\label{app:metric-defs}

Our evaluation protocol (\S\ref{sec:evaluation}) separates two automatic dimensions from the RAR evaluation. 
FG reports follow-up text quality, SUP reports score-update prediction quality 
(accuracy, MCC, and per-class P/R for \texttt{raise}/\texttt{keep}/\texttt{lower}). 
FG and SUP are deterministic post-hoc computations from model outputs. 

\paragraph{Notation.} Let $N$ be the number of evaluation instances (threads or papers, depending on dimension). For thread $i$:
\begin{itemize}[leftmargin=*,topsep=2pt,itemsep=0pt]
\item $y_i \in \{\text{lower},\text{keep},\text{raise}\}$ -- the reference ordinal label;
\item $\hat y_i$ -- the predicted argmax label;
\item $\hat P_i \in \Delta^3$ -- the predicted three-way posterior, with components $\hat P_i(c)$ for $c\in\{\text{raise},\text{keep},\text{lower}\}$, summing to $1$;
\item $d_i$ -- the observed reviewer follow-up text; $\hat d_i$ -- the predicted follow-up text; $r_i$ -- the initial review.
\end{itemize}

\subsubsection{FG: Follow-Up Text Quality}
\label{app:metric-dim1}

\paragraph{(1) BertScore-F1 (rescaled).}
Cosine similarity in contextual-embedding space, F1-style \citep{zhang2020bertscore}. We use the \texttt{bert\_score} library with \texttt{roberta-large} embeddings (chosen for safetensors availability) and the published baseline-rescaled mode so $0$ corresponds to the random-pair baseline. For each pair $(\hat d_i, d_i)$ the library extracts token-level embeddings $\mathbf{e}^{\hat d}_j$, $\mathbf{e}^{d}_k$, computes greedy-aligned precision $\hat R = \frac{1}{|d|}\sum_k \max_j \cos(\mathbf{e}^{\hat d}_j, \mathbf{e}^{d}_k)$ and recall $\hat P$ analogously, and reports $F_1 = 2\hat P \hat R / (\hat P + \hat R)$ rescaled against the random baseline. We report the mean F1 across instances. Implementation: \texttt{bertscore\_batch}.

\paragraph{(2) chrF++.}
Macro-average of character n-gram and word n-gram $F_2$ scores, following \citet{popovic2017chrfpp}. For each $n\in\{1,\ldots,6\}$ (character) and $n\in\{1,2\}$ (word), let $G_n(t)$ be the multiset of $n$-grams in text $t$. The $F_2$ for one $n$ is
\begin{equation*}
F_2 = \frac{(1+\beta^2)\,p\,r}{\beta^2 p + r}, \quad \beta = 2,
\end{equation*}
with $p = |G_n(\hat d) \cap G_n(d)| / |G_n(\hat d)|$ and $r = |G_n(\hat d) \cap G_n(d)| / |G_n(d)|$. chrF++ is the unweighted mean of the eight $F_2$ values. Implementation: \texttt{chrf\_pp}.

\paragraph{(3) ROUGE-L.}
Word-level longest common subsequence F1 \citep{lin2004rouge}. Let $\ell$ be the LCS length between the lowercased token sequences of $\hat d_i$ and $d_i$. Then $p=\ell/|\hat d_i|$, $r=\ell/|d_i|$, and ROUGE-L $= 2pr/(p+r)$. Implementation: \texttt{rouge\_l} (dynamic-programming LCS, no stemming).

\subsubsection{SUP: Score-Update Prediction}
\label{app:metric-dim2}

\paragraph{(4) Accuracy.}
The fraction of threads whose predicted label matches the observed score-update direction:
\begin{equation*}
\mathrm{Acc} = \frac{1}{N}\sum_i \mathbb{1}[\hat y_i = y_i].
\end{equation*}
Accuracy is intuitive but sensitive to class imbalance because \texttt{keep} is the majority class.

\paragraph{(5) Matthews correlation coefficient.}
We report the multi-class Matthews correlation coefficient (MCC; \citealp{matthews1975mcc}), which summarizes the full confusion matrix and is less dominated by the majority class than accuracy. Let $C$ be the $K\times K$ confusion matrix, where $C_{k\ell}$ counts reference class $k$ predicted as class $\ell$. Then
{\small
\begin{equation*}
\mathrm{MCC} =
\frac{\sum_{k,\ell,m} \bigl(C_{kk} C_{\ell m} - C_{k\ell} C_{mk}\bigr)}{\sqrt{\bigl(\sum_k r_k\bigr)^2-\sum_k r_k^2}\,\sqrt{\bigl(\sum_k c_k\bigr)^2-\sum_k c_k^2}},
\end{equation*}}
where $r_k=\sum_\ell C_{k\ell}$ and $c_k=\sum_\ell C_{\ell k}$ are row and column totals. MCC ranges from $-1$ to $1$; the main tables multiply it by $100$.

\paragraph{(6) Per-class precision and recall.}
For each class $c\in\{\texttt{raise},\texttt{keep},\texttt{lower}\}$, we report
\begin{equation*}
\mathrm{Prec}_c = \frac{\mathrm{TP}_c}{\mathrm{TP}_c+\mathrm{FP}_c},
\qquad
\mathrm{Rec}_c = \frac{\mathrm{TP}_c}{\mathrm{TP}_c+\mathrm{FN}_c}.
\end{equation*}
These columns make the prediction distribution visible, which is important because methods can obtain similar aggregate scores while trading off \texttt{raise} recall against \texttt{keep} recall or predicting the rare \texttt{lower} class very differently.

\subsubsection{RAR Quality}
\label{app:metric-dim3}

For RAR evaluation, instances are individual concerns $c$ within reviewer threads. \dialogic{} produces, for each concern, a structured row in the burden ledger (\S\ref{sec:dialogic-moves}) together with cited paper/rebuttal evidence spans $E_c$. The human evaluation protocol in Appendix~\ref{app:dim3-protocol} rates per-charge field correctness (charge, burden, defense move, severity) and thread-level RAR utility (coverage, prioritisation, trust); the one automatic concern-level metric is the faithful evidence rate.

\paragraph{(7) Faithful evidence rate.}
For each concern $c$, let $E_c$ be the set of evidence spans \dialogic{} cites to support its verdict. An annotator marks each span $e \in E_c$ as \emph{faithful} if (a)~$e$ appears verbatim in the source text (paper or rebuttal as labelled) and (b)~the annotator agrees that $e$ is relevant to concern $c$. Faithful evidence rate is
\begin{equation*}
\mathrm{FaithEv} = \frac{1}{\sum_c |E_c|} \sum_{c} \sum_{e \in E_c} \mathbb{1}[e \text{ is faithful}].
\end{equation*}
Implementation: a verbatim string match against the original paper and rebuttal texts (no fuzzy match), plus annotator relevance judgement.

\paragraph{Why these metrics.}
The metrics separate three failure modes: follow-up text fidelity, score-update prediction under imbalance, and RAR faithfulness. Within SUP we report accuracy, MCC, and per-class precision/recall; we omit macro-F1 because equal-weight averaging across the heavily imbalanced classes can obscure whether a method is over-predicting \texttt{raise}, collapsing to \texttt{keep}, or spuriously predicting \texttt{lower}. Within the RAR evaluation, the per-charge correctness rates and thread-level utility outcomes (Tables~\ref{tab:rar-partA},~\ref{tab:rar-partB}) describe how reliably the ledger reflects the source review--rebuttal exchange, and the faithful evidence rate tests whether cited evidence is both findable and relevant.

\subsection{Human RAR Evaluation Protocol}
\label{app:dim3-protocol}

This subsection documents the human evaluation protocol referenced in §\ref{sec:rar-human-eval}, 
which assesses both whether the burden ledger faithfully represents the underlying review--rebuttal exchange (Part~A, per-charge field correctness) and 
whether the assembled RAR is acceptable (Part~B, thread-level RAR assessment).

\paragraph{Sample.}
We construct an area-stratified sample of $21$ papers from the test set, equally split across three research areas: (i)~multi-agent / game-theoretic reinforcement learning, (ii)~object detection and segmentation, and (iii)~empirical analysis of large language model behaviour.
Each paper contributes two engaged reviewer threads, yielding $42$ threads and $209$ charge-level annotation units (mean ${\sim}5$ charges per thread).
Stratifying by research area lets us check that the protocol's conclusions hold across substantively different subfields rather than reflecting the quirks of a single area.

\paragraph{Annotators.}
Annotation is conducted in parallel by an LLM judge and a panel of three volunteer human experts.
The human panel consists of three PhD students in machine learning, one each from the reinforcement learning, computer vision, and natural language processing communities; each has prior peer-review experience at a major venue.
The three annotators are external volunteers and \emph{are not} authors of this paper.
Each annotator was assigned the seven papers in the research area matching their primary expertise.
The LLM judge is \texttt{claude-sonnet-4-5}  \citep{anthropic2025claudesonnet45} 
prompted in annotator mode (described below); 
it independently produces a judgement for every charge and every thread.

\paragraph{LLM protocol dry run.}
Before the human annotation phase, we used an LLM annotator to check whether the instructions, 
field definitions, and decision guides were sufficiently explicit to yield stable annotations. 
This step was used to refine the annotation instrument, not to replace the human expert judgments reported in the main evaluation. 
The LLM received the same information shown to human annotators: the review text, the relevant rebuttal segment, 
the cited paper excerpt when available, and the field definitions. 

Tables~\ref{tab:rar-partA} and~\ref{tab:rar-partB} report the human expert annotations as the primary evidence and 
include the LLM-judge annotations as a parallel reproducibility check. 

\paragraph{Part~A: per-charge field correctness.}
For each of the $209$ charges in the sample, the annotator rates four ledger fields on a three-way scale (\texttt{correct} / \texttt{partial} / \texttt{wrong}):
\begin{itemize}[leftmargin=*,topsep=2pt,itemsep=1pt]
\item \textbf{Charge fidelity ($c_j$).} Does the extracted charge faithfully express something the reviewer wrote?
\item \textbf{Burden correctness ($b_j$).} Does the burden correctly identify what the authors would have needed to establish to discharge the charge?
\item \textbf{Defense move accuracy ($m_j$).} Does the labelled move type match the rebuttal segment cited as evidence?
\item \textbf{Severity reasonableness ($\sigma_j$).} Is the severity label reasonable, given the charge and the paper?
\end{itemize}
Each row is annotated independently by the LLM judge and by the assigned human expert.
We report the per-field correctness rate and the proportion of rows on which all four fields are simultaneously correct (Table~\ref{tab:rar-partA}).

\paragraph{Part~B: RAR assessment.}
For each of the $42$ threads in the sample, the annotator is shown the original review, the author rebuttal, and the full assembled RAR, and answers three questions from an area chair's standpoint:
\begin{itemize}[leftmargin=*,topsep=2pt,itemsep=1pt]
\item \textbf{Coverage.} Does the RAR cover every major concern in the review (\texttt{full} / \texttt{partial} / \texttt{missing})?
\item \textbf{Prioritisation.} Is the first-listed charge in the RAR an acceptable headline for the thread (\texttt{yes} / \texttt{acceptable} / \texttt{no})?
\item \textbf{Trust.} Would the annotator act on the RAR directly, only after a spot-check, or not at all (\texttt{act} / \texttt{spot-check} / \texttt{not-at-all})?
\end{itemize}
The thread is annotated by both the LLM judge and the assigned human expert in parallel, following the same protocol as Part~A.
Results are reported in Table~\ref{tab:rar-partB}.

\paragraph{Annotation logistics.}
The annotation interface presents one charge or one thread at a time, with the LLM judge's verdict and \dialogic{}'s own labels hidden from the human annotator.
The full briefing document, decision guides, and the $209$-row annotation export (released with consent from the volunteer annotators) accompany the benchmark under CC-BY~4.0 in the supplementary materials.

\subsection{Cross-Backbone Reproduction}
\label{app:codex-backbone}

Cross-backbone reproduction should use the same task input boundary as the main method: the paper $p$, the initial review $r$, 
and the author rebuttal $a$.

Table~\ref{tab:cross-backbone-gpt54mini} reports the resulting reproduction on the $n{=}1{,}467$ test set used in Table~\ref{tab:main}.

\input{sections/tables/tab_cross_backbone_gpt54mini_prb_only}

\section{The Use of AI Tools in This Research}
\label{app:ai-tools}
Gemini~3~\citep{google2025gemini3}, and Gemini~3.1~Pro~\citep{google2026gemini31pro} 
were used in a limited capacity to improve writing quality, 
including checking grammar and rephrasing certain expressions with better sentence structures. 
In addition, we used them for formatting LaTeX tables and Matplotlib figures.
However, we came up with the research ideas, conducted the analyses, and presented the contents without using AI tools.

\section{Ethical Considerations}
\label{app:ethics}
\input{sections/9_ethics}

\section{Limitations}
\label{app:limitations}
\input{sections/8_limitations}

%% file: supplementary/sections/tables/tab_cross_backbone_gpt54mini_prb_only.tex
\begin{table}[t]
\centering
\small
\setlength{\tabcolsep}{4pt}
\begin{tabularx}{\columnwidth}{@{}>{\raggedright\arraybackslash}Xrr@{}}
\toprule
\textbf{Method} & \textbf{Acc} & \textbf{MCC} \\
\midrule
TreeReview & 52.2 & ${+11.8}$ \\
Direct LLM & 39.1 & ${+3.8}$ \\
\dialogic{} & 70.9 & ${+26.5}$ \\
\bottomrule
\end{tabularx}
\caption{Cross-backbone reproduction on the $n{=}1{,}467$ test set using \texttt{gpt-5.4-mini}.}
\label{tab:cross-backbone-gpt54mini}
\end{table}

%% file: supplementary/sections/9_ethics.tex
\dialogic{} is intended as a decision-support tool for human expert reviewers, not as a replacement for human reviewers.
This intended use follows the broader view that computational peer-review systems should support human deliberation rather than automate acceptance or rejection decisions \citep{shah2022challenges,liang2024can}. 
We note five considerations.

\textbf{Data sources and reviewer privacy.} All data comes from publicly accessible OpenReview pages. Because \dialogic{} performs no gradient training and uses no learned-parameter calibration, there is no ``supervision target'' that could identify individual reviewers. We redistribute metadata, note identifiers, and data-preparation scripts rather than raw review text or reviewer identifiers, and we do not attempt to link reviewers across venues or years.

\textbf{Empirical, not normative.} \dialogic{} estimates what reviewers \emph{would} have believed given the rebuttal and their initial review, not what they \emph{should} have believed. \bench{} inherits whatever stylistic, institutional, and reputational biases exist in its training venues \citep{stelmakh2021prior,liang2024can}. \dialogic{} takes no venue identifier as input but still inherits whatever biases are reflected in the LLM backbones used. 
We present the Adjudication Report and $\widehat{\Delta s}$ prediction as empirical decision-support signals, not as normatively correct recommendations.

\textbf{Author-side optimisation risk.} The Adjudication Report's per-charge validity/soundness/sufficiency (V/S/F) verdicts (\S\ref{sec:method}) could in principle be used by authors to score draft rebuttals against \dialogic{}'s argumentation-theoretic rubric and iteratively optimise rebuttal text to maximise predicted resolution. We do not release such an author-side optimisation tool, and we explicitly warn against it: a rebuttal optimised against \dialogic{}'s judgments would over-fit to the surface features the LLM detects (effort, structure, specific phrasing) without necessarily improving the underlying paper. Two argumentation-theoretic design choices in \dialogic{} mitigate but do not eliminate this risk: (i)~the \emph{soundness} judgement requires defense premises to be supported by paper text, prior work, or experimental data, penalising rebuttals that decorate without substance; (ii)~the explicit \emph{defense\_move} taxonomy (notably \textsc{deferral} and \textsc{silence}) makes it harder for a vague but stylistically polished rebuttal to receive credit it has not earned. We release the prompts and the V/S/F rubric openly so that the community can audit and improve these protections; we do not release a system tuned for author-side rebuttal generation.

\textbf{$\Delta s$ prediction is bounded; do not deploy autonomously.} Our rationality analysis establishes that $\Delta s$ prediction is bounded by reviewer idiosyncrasy unobservable to any method using only $(p, r, a)$. Deployment must keep humans in the loop. The Adjudication Report is the AC-actionable deliverable; the $\Delta s$ prediction is a soft directional signal whose deployment value is in supporting AC deliberation alongside the per-charge V/S/F trail, not in replacing AC judgment.

\textbf{Reproducibility limits.} Our experiments use Claude~Haiku~4.5 for the main experiments, \texttt{gpt-5.4-mini} for cross-backbone reproduction and label extraction, and Claude~Sonnet~4.5 for the LLM-judge dry run. 
Calls are accessed through public APIs; reproducibility depends on vendor model-snapshot stability. 
We pin model-version strings in the release and report cross-backbone checks to bound vendor-specific behavior, but we cannot eliminate API-side variance.

%% file: supplementary/sections/8_limitations.tex
\noindent This study has three main limitations.

First, the task formulation and method design rest on a bounded-input rationality assumption: the system predicts what follows from the manuscript, the initial review, and the rebuttal, $(p,r,a)$. 
Real reviewing also depends on factors outside this input boundary, including reviewer expertise and taste, calibration habits, transient attention or workload, and later cross-reviewer discussion. 
Conditioning on such factors might improve fit to observed score-update distributions, but it would also shift the task from rebuttal-conditioned adjudication toward modelling reviewer idiosyncrasy. 
This assumption constrains the empirical ceiling of any silent-reviewer method (the rationality analysis in Section 5.5 quantifies it), 
but it matches the normative standard for peer review: decisions should be grounded in the paper, the review, and the authors' response.

Second, score updates outside ICLR~2023, for which the OpenReview API does not expose dual archival snapshots, 
are recovered by an LLM extractor from the reviewer's follow-up text. 
Recovered labels are silver in spirit: the step is not a direct observation of the reviewer's numerical action. 
We mitigate the resulting label-quality concern through a strict extraction protocol that routes ambiguous follow-ups to a 
\texttt{skip} class and excludes them from the directional pool, and a human validation in which three independent annotators agreed with 
the extractor on $98\%$ of a $100$-sample sub-pool at perfect inter-annotator agreement (\S\ref{app:silver-protocol}). 
The directional labels used in evaluation are therefore high-precision, 
but they remain LLM-mediated; a fully directly-observed extension would require either 
dual archival snapshots from each venue or large-scale human re-annotation.

Third, although \bench{} is large enough to train supervised models for follow-up generation and score-update prediction, 
this paper does not include any supervised-learning method. 
Silent-reviewer assistance requires evidence-grounded reasoning across the paper, the initial review, and the rebuttal. 
Training a supervised model over these long inputs, while also matching the reasoning trace exposed by the burden ledger, would require substantial compute and careful compute-matched baselines. 
We therefore focus in this paper on establishing the task, benchmark, and an auditable zero-shot reasoning baseline. 
Supervised approaches, including distilling smaller models from \dialogic{}'s burden ledgers or fine-tuning on the released training-available pool, are natural directions for future work.